\documentclass[pdflatex,sn-apa,iicol]{sn-jnl}

\usepackage{graphicx}%
\usepackage{multirow}%
\usepackage{amsmath,amssymb,amsfonts}%
\usepackage{amsthm}%
\usepackage{mathrsfs}%
\usepackage[title]{appendix}%
\usepackage{xcolor}%
\usepackage{textcomp}%
\usepackage{manyfoot}%
\usepackage{booktabs}%
\usepackage{algorithm}%
\usepackage{algorithmicx}%
\usepackage{algpseudocode}%
\usepackage{listings}%

\usepackage{array}
\usepackage{colortbl}
\usepackage{makecell}
\usepackage{xurl}

\usepackage{CJKutf8}

\theoremstyle{thmstyleone}%

\theoremstyle{thmstyletwo}%

\theoremstyle{thmstylethree}%

\begin{document}
\begin{CJK*}{UTF8}{gbsn}

\title[Article Title]{NIFS: Neuro-Inspired Interpretable Image-to-fMRI Synthesis via Semantic Probes}

\author[1]{\fnm{Guoying} \sur{Sun}}%
\author*[2,3]{\fnm{Weiyu} \sur{Guo}}
\author[1]{\fnm{Tong} \sur{Shao}}%
\author[1]{\fnm{Haijin} \sur{Zeng}}%
\author[1]{\fnm{Jie} \sur{Liu}}%
\author[3]{\fnm{Yandong} \sur{Guo}}%
\author*[1]{\fnm{Jingyong} \sur{Su}}\email{sujingyong@hit.edu.cn}
\email{guoweiyu96@gmail.com}

\affil[1]{\orgdiv{School of Computer Science and Technology}, \orgname{Harbin Institute of Technology (Shenzhen)}, \city{Shenzhen}, \country{China}}

\affil[2]{\orgdiv{Multimedia Laboratory}, \orgname{The Chinese University of Hong Kong}, \orgaddress{\city{Hong Kong}, \country{China}}}

\affil[3]{\orgname{AI\textsuperscript{2} Robotics}, \orgaddress{\city{Shenzhen}, \country{China}}}

\abstract{
Neural encoding models aim to synthesize brain responses from visual stimuli, offering computational insights into human visual understanding. 
Synthesizing functional Magnetic Resonance Imaging (fMRI) is valuable for its high spatial resolution. However, this task remains challenging because of the large semantic gap between visual pixels and neural activations, as well as data scarcity caused by high acquisition costs. Conventional paradigms rely on a pretrained feature space for semantic alignment, yet this space is optimized for vision-language tasks rather than neural alignment. Consequently, they only coarsely reduce the semantic gap and do not explain how visual input drives neural responses. Their high dimensionality further makes training prone to overfitting under limited fMRI data. To address these limitations, we propose \textbf{NIFS}, a \textbf{N}eurocognitive prior-guided \textbf{I}nterpretable \textbf{f}MRI \textbf{S}ynthesis framework. 
NIFS translates brain-region functions into semantic probes and then uses a vision-language model to score each image against them. The resulting confidence scores form a low-dimensional, interpretable representation for aligning visual stimuli with fMRI responses. 
By associating each feature dimension with a neurocognitive prior, NIFS enables fine-grained semantic interpretation and analysis of the cortical localization of visual attributes. The probe-brain correspondences reflect the functional organization of the visual cortex, including low-level visual processing, category selectivity, and retinotopic mapping.
Furthermore, NIFS leverages low-dimensional representations and associations with historical samples to substantially reduce data requirements for few-shot fMRI synthesis.
Extensive experiments demonstrate that NIFS achieves state-of-the-art voxel-level and semantic-level fidelity, exhibiting strong few-shot robustness and establishing an interpretable foundation for fMRI encoding. Codes will be released.
}


\maketitle

\begin{figure*}[t]
    \centering
    \includegraphics[width=\textwidth]{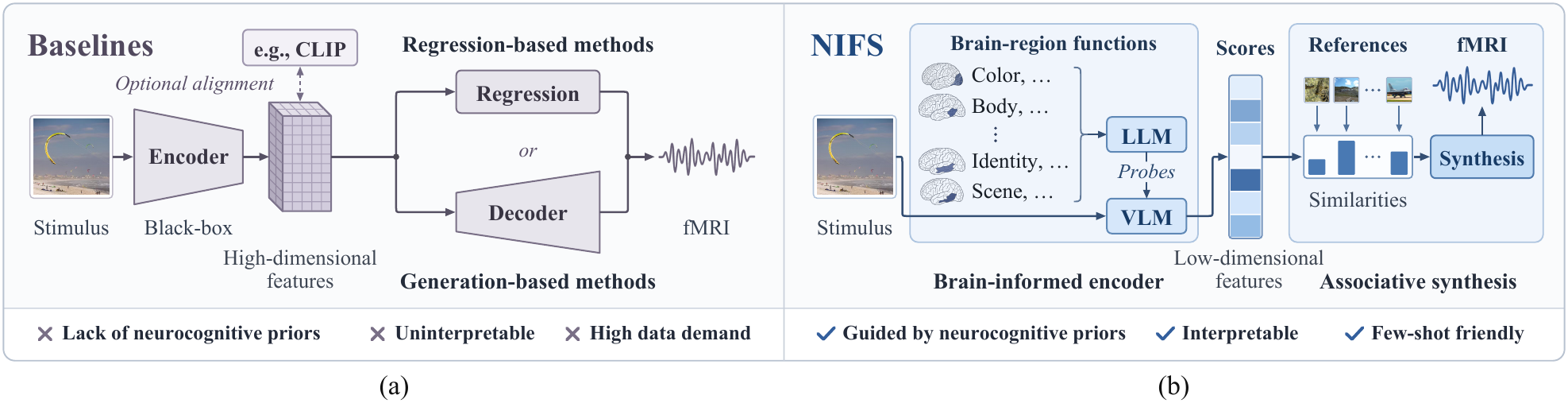}
    \caption{\textbf{Comparison of fMRI synthesis paradigms.} \textbf{(a) Baselines:} Previous black-box features lack interpretability, require large amounts of training data, and struggle to bridge cross-modal semantic gaps. \textbf{(b) NIFS:} Incorporating brain region priors mitigates semantic discrepancies, enables intrinsic interpretability and efficient synthesis, improving robustness under few-shot settings.}
    
    \label{fig:motivation}
\end{figure*}

\section{Introduction}
Elucidating how visual stimuli are transformed into neural activity patterns remains a challenge in computational neuroscience. Neural encoding \citep{han2019variational, wang2023better, luo2023brain, yang2023memory, adeli2023predicting} provides a computational paradigm by learning the mapping from vision to brain. Functional Magnetic Resonance Imaging (fMRI) serves as the primary non-invasive modality for probing visual cortex representations due to its high spatial resolution \citep{logothetis2008we}. Developing visual encoding \citep{allen2022massive, naselaris2011encoding} based on fMRI not only advances understanding of human visual processing \citep{yamins2016using}, but also establishes a foundation for downstream applications, including neural decoding \citep{takagi2023high,yang2026brain3d,nguyen2026cobra}, brain-computer interfaces \citep{chaudhary2016brain}, and computational cognitive modeling \citep{kriegeskorte2018cognitive}.

Despite its promise, synthesizing fMRI signals from visual stimuli remains a challenge, due to the semantic gap between visual pixels and neural activations. Conventional encoding methods \citep{han2019variational, wang2023better, luo2023brain, yang2023memory,adeli2023predicting, liang2024unidirectional, ma2024large, beliy2024wisdom,chen2026beyond} typically adopt a regression-based paradigm, extracting visual features using pretrained vision–language models (VLMs) and mapping them directly to fMRI voxels. For instance, NRF \citep{chen2026beyond} linearly projects multi-scale CLIP features \citep{radford2021learning} into the standardized MNI brain space \citep{evans2012brain}. 
Recent approaches such as MindSimulator \citep{bao2025mindsimulator} and SynBrain \citep{mai2025synbrain} adopt autoencoder-like architectures inspired by text-to-image generation \citep{rombach2022high}, align visual and fMRI features in a shared latent space, and generate voxel-wise fMRI responses conditioned on input images.

The two pipelines described above are illustrated in Fig.~\ref{fig:motivation}(a). Although they have improved fMRI encoding, several limitations remain unresolved. \textit{1) Limited interpretability}: pretrained or generative models improve representational capacity, yet their black-box nature renders both visual features and mapping to neural activations uninterpretable. \textit{2) Absence of neurocognitive priors}: they are vision-centric and overlook neurocognitive priors of fMRI, leading to imbalanced cross-modal alignment and physiological implausibility. \textit{3) High data demand}: they typically require large-scale training data and are prone to overfitting~\citep{allen2022massive,beliy2019voxels} given the inherent scarcity of fMRI datasets. These limitations raise a central question: 
\textit{Can we achieve interpretable, physiologically plausible, and data-efficient fMRI synthesis?}

Given the limited size and visual diversity of paired image-fMRI datasets, learning the mapping from visual stimuli to neural responses solely from data is challenging. However, existing knowledge of the human visual system provides valuable neurocognitive priors that can constrain this mapping.
Specifically, distinct visual cortical regions exhibit consistent response preferences for particular visual categories and stimulus properties across individuals~\citep{kanwisher2010functional, grill2014functional, huth2012continuous}.
This consistency suggests that brain-region functions can provide shared guidance for constructing interpretable features that reflect established principles of neural encoding across individuals. 
Moreover, prior visual experience contributes to the perception of new stimuli~\citep{albright2012perception, bar2009proactive}.
Inspired by this observation, we leverage semantic similarities between novel and previously observed stimuli to make more efficient use of limited paired image-fMRI training data.
Together, these neurocognitive principles offer complementary guidance for learning image–fMRI mappings when training data are limited.

Building on these neurocognitive principles, we propose \textbf{NIFS}, a \textbf{N}eurocognitive prior-guided \textbf{I}nterpretable \textbf{f}MRI \textbf{S}ynthesis framework. As shown in Fig.~\ref{fig:motivation}(b), NIFS first identifies the visual properties associated with the known functions of each brain region and decomposes them into fine-grained attributes. These attributes are then translated into semantic probes that query the presence of specific visual attributes in an image. For each image, the confidence scores associated with these probes collectively form a low-dimensional semantic feature vector. Within this space, an associative synthesis module leverages semantic similarities between the current stimulus and previously observed stimuli with known fMRI responses to synthesize the corresponding fMRI signal.

The resulting semantic feature space is inherently interpretable, as each dimension corresponds to a semantic probe with a well-defined meaning. By examining the correspondence between individual probes and brain activity, we can identify the cortical regions associated with specific visual attributes. The observed probe-brain correspondences are consistent with the functional organization of the visual cortex, including low-level visual processing, category selectivity, and retinotopic mapping, supporting the physiological plausibility of NIFS. Finally, the combination of a low-dimensional prior-guided semantic space and associative synthesis enables high-fidelity fMRI synthesis (e.g., 3.9\% CLIP improvement), while maintaining strong generalization and robustness in low-data settings. In summary, our core contributions are threefold:

\begin{itemize}
    \item We propose NIFS, a novel fMRI synthesis framework grounded in neurocognitive insights.
    It translates brain-region priors into visual probes to construct a biologically grounded semantic space, and uses inter-stimulus semantic relationships to facilitate faithful fMRI synthesis.
    \item 
    We propose an interpretability analysis strategy built upon NIFS that enables the cortical localization of visual attributes. By mapping semantic probes to fMRI, NIFS reveals fine-grained vision-brain correspondences consistent with low-level visual processing, high-level semantic processing, and retinotopic organization, supporting its biological plausibility.
    \item Extensive experiments demonstrate that NIFS achieves state-of-the-art (SOTA) performance at both voxel and semantic levels, exhibiting remarkable robustness in few-shot and out-of-distribution settings.
\end{itemize}

\section{Related Works}
\subsection{Visual-to-fMRI Encoding}
Bridging computer vision and neuroscience, visual encoding aims to predict stimulus-evoked fMRI responses from visual inputs. Existing approaches can be broadly categorized into regression-based and generative methods. Regression-based approaches typically learn a mapping from visual features extracted by pretrained models to voxel-level neural activity~\citep{han2019variational, wang2023better, luo2023brain, yang2023memory}. Recent advances improve this mapping through architectural optimizations, including region-specific learnable embeddings and large-kernel convolutions~\citep{adeli2023predicting, liang2024unidirectional, ma2024large, beliy2024wisdom}, or by incorporating MNI coordinates to model the spatial organization of neural responses~\citep{chen2026beyond}. These methods primarily focus on improving the mapping between visual representations and neural activity.

To account for neural variability, recent studies have explored generative approaches to capture the one-to-many relationship between visual stimuli and fMRI responses. Representative methods include the diffusion-based MindSimulator~\citep{bao2025mindsimulator} and the variational autoencoder-based SynBrain~\citep{mai2025synbrain}, both of which leverage pretrained CLIP features to facilitate cross-modal alignment. However, these methods involve complex multi-stage training procedures and are susceptible to overfitting when paired image-fMRI data are scarce. Moreover, deterministic components may constrain the diversity of synthesized neural responses, while the implicit nature of their latent representations complicates the interpretation of vision-brain correspondences.

Despite their differences in modeling strategies, both paradigms largely rely on high-dimensional visual representations optimized for general visual or vision-language tasks. The lack of explicit neurocognitive priors in feature construction makes it difficult to establish the functional relevance of individual feature dimensions to neural responses. Furthermore, learning mappings from high-dimensional representations can be challenging under limited paired data, highlighting the importance of effective visual representations for cross-modal alignment.

\subsection{fMRI-to-Visual Decoding}
Visual decoding aims to reconstruct visual stimuli from brain activity, providing insights into how visual information is represented in the human brain. Recent advances in diffusion models have substantially improved the perceptual quality and semantic fidelity of images reconstructed from fMRI signals~\citep{takagi2023high, ozcelik2023natural, scotti2024reconstructing, scotti2024mindeye2, neuropictor}. Beyond image reconstruction, visual decoding provides a complementary means of evaluating whether synthesized fMRI responses preserve the visual information contained in the original stimuli. Following previous studies~\citep{chen2026beyond, bao2025mindsimulator, mai2025synbrain}, we adopt MindEye2~\citep{scotti2024mindeye2} to evaluate the semantic fidelity of synthesized fMRI through downstream image reconstruction.

To bridge the semantic gap between neural activity and visual stimuli, recent approaches increasingly leverage the pretrained semantic representations of VLMs to facilitate cross-modal alignment~\citep{cammarota2025bridging}. For example, SynMind~\citep{yang2026synmindreducingsemantichallucination} exploits VLMs to enrich semantic descriptions of visual stimuli and mitigate semantic hallucinations during reconstruction. NEURONS~\citep{lu2026a} further incorporates insights from the functional organization of the visual cortex by decomposing visual understanding into specialized semantic subtasks using VLMs. These approaches illustrate how semantic knowledge and neurocognitive priors can contribute to the alignment of visual and neural representations.

The dimensionality and semantic structure of intermediate representations also play important roles in cross-modal learning. BrainBits~\citep{mayo2024brainbits} demonstrates considerable redundancy in fMRI signals, highlighting the potential of compact representations for preserving informative visual content. Similarly, semantic bottlenecks in computer vision associate intermediate feature channels with explicit visual concepts to improve interpretability~\citep{losch2021semantic}. Together, these findings motivate the exploration of compact, semantically structured representations that facilitate cross-modal alignment while preserving the interpretability of individual features.

\subsection{Interpretable Representations}

Interpretable representation learning aims to associate model features with explicit concepts or attributes, making their semantic meanings and contributions to predictions easier to understand. In computer vision, this objective has been explored through concept bottlenecks, semantic alignment, and disentangled representations of meaningful factors~\citep{koh2020concept, losch2021semantic, oikarinen2023labelfree, mikriukov2025local, wang2019adversarial}. By establishing explicit correspondences between feature dimensions and human-understandable attributes, these approaches facilitate the interpretation of intermediate representations and help identify the visual properties underlying model predictions.

\begin{figure*}[t]
    \centering
    \includegraphics[width=\textwidth]{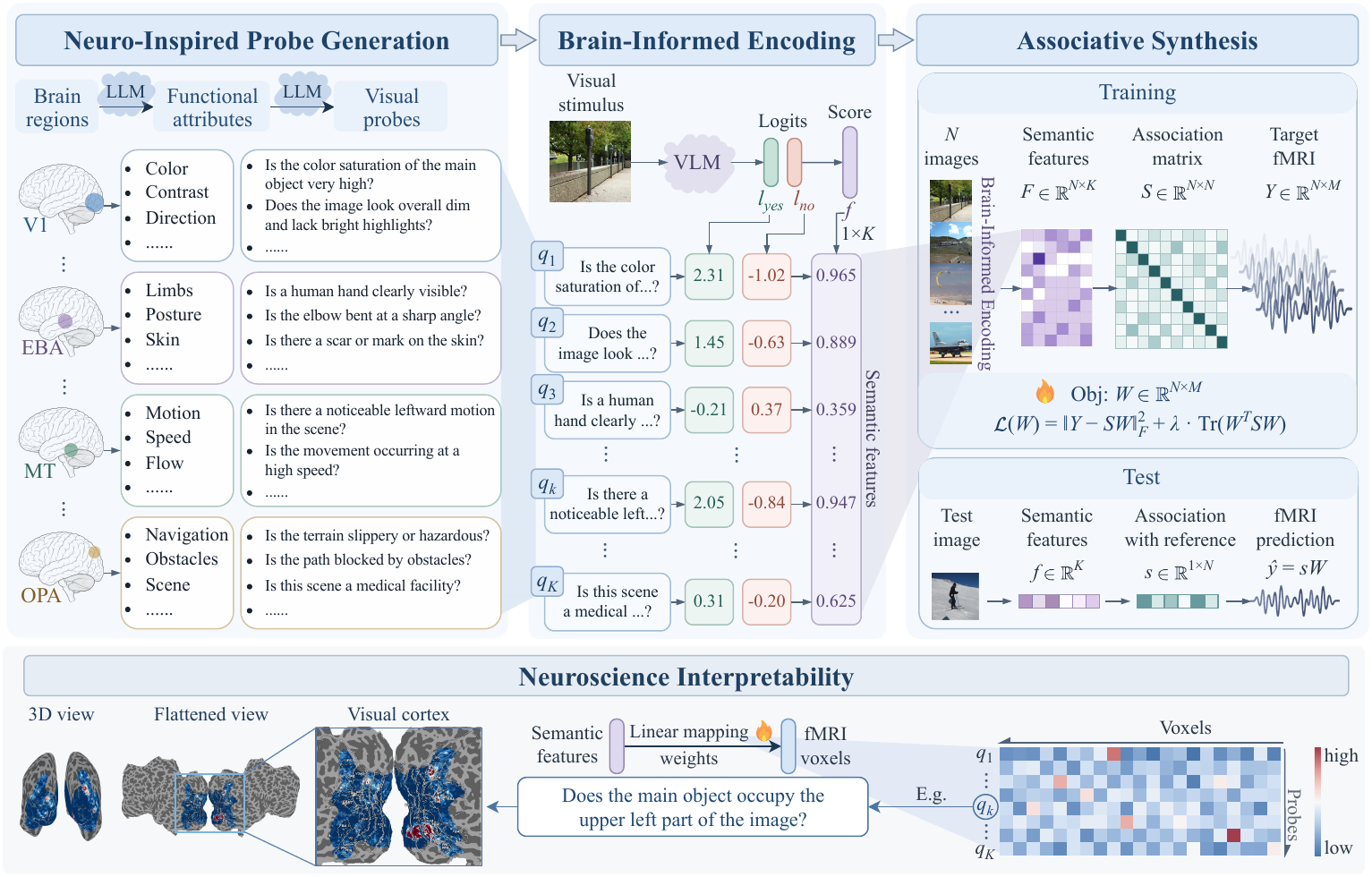}
    \caption{\textbf{Overview of the proposed NIFS framework.} Guided by neurocognitive priors, an LLM translates regional brain functions into fine-grained textual visual probes. NIFS then employs a VLM to evaluate images against these probes and aggregates the confidence scores into low-dimensional features. It synthesizes fMRI by modeling the relationships among samples in this feature space. Finally, each feature dimension is linked to its probe, enabling fMRI attribution and interpretability.}
    \label{fig:method}
\end{figure*}

In neuroscience, interpretable representations have attracted increasing attention for understanding the relationship between external stimuli and neural activity. Recent studies employ natural-language questions to define interpretable semantic features for predicting language-evoked fMRI responses~\citep{benara2024crafting, singh2025evaluating}, as well as to map fMRI activity into a low-dimensional visual-semantic space for image reconstruction~\citep{cammarota2025bridging}. Other research investigates the interpretability of visual neural encoding models by identifying image features that drive voxel-wise responses and characterizing functional selectivity in the visual cortex~\citep{grosbard2026mechanistically}. These studies demonstrate the potential of semantically structured representations for relating individual stimulus attributes to neural responses.

Despite these advances, the use of brain-region functional knowledge to guide the construction of interpretable visual representations for image-to-fMRI prediction remains underexplored. To address this gap, NIFS translates neurocognitive priors into fine-grained visual probes spanning multiple levels of visual processing, from low-level visual attributes to high-level semantics. The resulting compact representation assigns an explicit semantic meaning to each feature dimension, facilitating data-efficient fMRI synthesis and enabling the cortical localization of visual attributes through the analysis of probe-brain correspondences.

\section{Methodology}
\label{sec:method}
\label{sec:moredetails}\label{sec:appendix_nipg}
We aim to leverage neurocognitive priors to develop an interpretable and data-efficient framework for image-to-fMRI synthesis. 
To this end, we propose NIFS, which comprises three components as illustrated in Fig.~\ref{fig:method}. 
(1) \textbf{Neuro-Inspired Probe Generation:} NIFS uses a large language model (LLM) guided by neurocognitive priors to decompose regional brain functions into fine-grained attributes and convert them into textual visual probes. (2) \textbf{Brain-Informed Encoding:} We use VLMs to evaluate images with these probes and extract confidence scores to aggregate semantic features. (3) \textbf{Associative Synthesis:} Within the constructed feature space, NIFS fits fMRI responses of specific semantics by modeling the relationships among samples.

\subsection{Neuro-Inspired Probe Generation}
Previous models~\citep{han2019variational,luo2023brain,bao2025mindsimulator,mai2025synbrain} rely on direct semantic alignment, which fails to bridge the cross-modal gap and yields black-box features with limited interpretability. To address this limitation, we translate brain functions into image-related queries, termed \textit{visual probes}. This strategy leverages the reasoning capabilities of the LLM, providing an interpretable foundation for our feature space.

To translate abstract brain region priors into concrete visual descriptions, we leverage LLMs (denoted as \(\mathcal{G}_L\)) for their extensive open-world knowledge and semantic reasoning capabilities. Specifically, we design a systematic two-stage generation process.

\textbf{Phase I: Regional Function Decomposition.}
Let \(\mathcal{R} = \{R_1, \dots, R_{N_R}\}\) denote the set of cortical regions of interest (ROIs) involved in visual processing, each represented by its corresponding label. These regions provide complementary neurocognitive priors for visual probe generation, spanning low-level visual attributes and high-level semantic concepts. For example, V1 is sensitive to low-level visual attributes such as orientation and contrast, whereas VWFA-1, FFA-1, EBA, and PPA exhibit selectivity for written words, faces, bodies, and scenes, respectively.

To make abstract brain-region functions computable, we prompt \(\mathcal{G}_L\) with a decomposition template \(P_D\) that instructs the model to act as a neuroscience expert, identify fine-grained functional subcategories for each ROI, and explain the underlying neural mechanisms and corresponding principles for visual probe design. This process yields a set of distinct, fine-grained functional attributes expressed as
\begin{equation}
F_{r,d} = \mathcal{G}_L(R_r, P_D)^{(d)}, \quad d \in \{1, 2, \dots, N_{F_r}\},
\end{equation}
where \(F_{r,d}\) denotes the \(d\)-th attribute for region \(R_r\), and \(N_{F_r}\) is the region-specific number of attributes. For instance, the fine-grained functional attributes identified for V1 include ``Color'' and ``Contrast'', while those for EBA include ``Limbs'' and ``Posture''.

\textbf{Phase II: Visual Probe Instantiation.}
These attributes serve as contextual constraints for generating concrete visual probes. Specifically, we prompt \(\mathcal{G}_L\) with a formulation template \(P_F\) that instructs the model to generate diverse, non-redundant yes/no questions for each functional attribute \(F_{r,d}\). Each question targets a distinct aspect of the corresponding attribute and must be answerable directly from the visual content of natural images. The resulting visual probes are formulated as
\begin{equation}
Q_{r,d,i} = \mathcal{G}_L(F_{r,d}, P_F)^{(i)}, \quad i \in \{1, 2, \dots, N_{Q_{r,d}}\},
\end{equation}
where \(Q_{r,d,i}\) denotes the \(i\)-th visual probe for attribute \(F_{r,d}\), and \(N_{Q_{r,d}}\) is the attribute-specific number of probes. As illustrated in Fig.~\ref{fig:method}, the attribute ``Color'' associated with V1 can be instantiated as the visual probe ``Is the color saturation of the main object very high?'', while the attribute ``Posture'' associated with EBA can be instantiated as ``Is the elbow bent at a sharp angle?'' These binary questions are evaluated in the subsequent module to derive continuous activation probabilities.

To simplify subsequent modules, we group all probes into
a single set and reindex them accordingly:
\(\mathcal{Q} = \{\mathbf{q}_1, \mathbf{q}_2, \dots, \mathbf{q}_K\}\),
where \(\mathbf{q}_k\) represents the \(k\)-th individual query
probe vector, and \(K\) is the total number of accumulated
probes. Notably, \(\mathcal{Q}\) is generated only once offline
and serves as a globally shared prior for the entire dataset,
avoiding repeated generation.

\textbf{Analysis.} The total number of probes \(K\) naturally defines the dimensionality of the subsequent feature space. It essentially uses brain-region functions as heuristic rules for constructing the space, expanding semantic coverage and reducing noise. This design offers two fundamental advantages. First, it ensures interpretability of our NIFS: each feature dimension corresponds to a biologically-driven semantic probe \(\mathbf{q}_k\), enabling attribution of visual attributes to specific neural activations (see Sec.~\ref{sec:experiments_interpretability}). Second, projecting high-dimensional visual stimuli into this compact \(K\)-dimensional probe space inherently performs semantic dimensionality reduction, filtering brain-irrelevant visual redundancy and mitigating neural noise, thereby alleviating data scarcity and overfitting.

\subsection{Brain-Informed Encoding}
\label{sec:brainlike_encoding}
To construct semantic features via the established probes for subsequent fMRI alignment, we leverage the VLM, denoted as \(\mathcal{G}_V\), to translate probes $\mathbf{q}$ into continuous activation scores given visual stimuli \(\mathbf{x}\). It integrates shared brain region priors with the instance-specific visual information of the image.

Specifically, given an input image \(\mathbf{x}_j\) and the \(k\)-th visual probe \(\mathbf{q}_k \in \mathcal{Q}\), we prompt \(\mathcal{G}_V\) with a query template \(P_Q\) that instructs the model to assess the presence of the corresponding visual attribute using one of two response tokens, ``1'' (Yes) or ``0'' (No). To capture the degree of attribute presence beyond discrete binary predictions, we extract the corresponding logits \(l_k^{\text{yes}}\) and \(l_k^{\text{no}}\) from \(\mathcal{G}_V(\mathbf{x}_j, \mathbf{q}_k, P_Q)\). The continuous feature value \(f_j^{(k)}\), representing the activation intensity of the \(k\)-th visual probe (i.e., the probability of attribute presence), is computed via the softmax function:
\begin{equation}
f_j^{(k)} = \frac{\exp(l_k^{\text{yes}})}{\exp(l_k^{\text{yes}}) + \exp(l_k^{\text{no}})} \in [0,1].
\end{equation}

By evaluating all \(K\) probes in \(\mathcal{Q}\), we concatenate the individual probe activations to form the final semantic feature vector \(\mathbf{f}_j\) for the image \(\mathbf{x}_j\):
\begin{equation}
    \mathbf{f}_j = \text{Concat}\left(f_j^{(1)}, f_j^{(2)}, \dots, f_j^{(K)}\right) \in \mathbb{R}^K.
\end{equation}

\textbf{Analysis.} Biologically, distinct neural populations act as specialized detectors for specific visual attributes, with activation strength proportional to stimulus salience. This module mimics it by treating brain-region-specific probes as analogous neural units: a high probability score \(f_j^{(k)}\) indicates a salient attribute and strong probe activation. This design offers two advantages. First, unlike entangled embeddings (e.g., CLIP) whose dimensions lack explicit meaning, we design a low-dimensional feature space where each dimension aligns with a biological prior, making the fMRI mapping weights directly interpretable (the right of Fig.\ref{fig:method}) and transparently capturing semantic-to-brain activation patterns (Sec.\ref{sec:experiments_interpretability}). Second, mapping discrete text queries to continuous [0,1] scores preserves neural response smoothness, capturing subtle visual variations and mitigating noise (see Sec.~\ref{sec:experiments_ablation}).

\subsection{Associative Synthesis}
Motivated by the role of prior visual experience in perception~\citep{albright2012perception,bar2009proactive}, we synthesize fMRI responses by relating a test image to reference images with known brain responses. The module uses semantic similarities among the extracted features to define an association-based mapping from the low-dimensional semantic space to high-dimensional fMRI signals.

\textbf{Training Phase.} During training, a set of \(N\) reference images is first processed by the preceding Brain-informed Encoding module. Let \(\mathbf{F} \in \mathbb{R}^{N \times K}\) denote the semantic feature matrix of these reference images, where its \(i\)-th row \(\mathbf{f}_i \in \mathbb{R}^K\) represents the semantic feature vector of the \(i\)-th sample. Let \(\mathbf{Y} \in \mathbb{R}^{N \times M}\) be the target matrix of their corresponding ground-truth (GT) fMRI signals. To capture associations, we construct a semantic association matrix \(\mathbf{S} \in \mathbb{R}^{N \times N}\). Instead of absolute spatial distances, we quantify pattern similarity using exponentiated Pearson correlation:
\begin{equation}
S_{ij} = \exp\left(\text{Pear}(\mathbf{f}_i, \mathbf{f}_j)\right).
\end{equation}
This metric emphasizes relative activation patterns across visual samples, offering a robust measure of semantic similarity (see Sec.~\ref{sec:experiments_ablation}). Based on \(\mathbf{S}\) and \(\mathbf{Y}\), the cross-modal mapping is formulated as a regularized least-squares optimization to learn a weight matrix \(\mathbf{W} \in \mathbb{R}^{N \times M}\):
\begin{equation}
\mathcal{L}(\mathbf{W}) = \|\mathbf{Y} - \mathbf{S}\mathbf{W}\|_F^2 + \lambda \text{Tr}(\mathbf{W}^T \mathbf{S} \mathbf{W}),
\label{eq:zhengzehua}
\end{equation}
where \(\| \cdot \|_F\) is the Frobenius norm and \(\lambda\) is the regularization parameter. \(\mathbf{W}\) maps associations to the fMRI space. 
The model uses relationships between previously observed image-fMRI pairs to inform predictions for a new image. This is implemented through the kernel ridge regression formulation in Eq.~\ref{eq:zhengzehua}, using the semantic association matrix \(\mathbf{S}\).

\textbf{Inference Phase.} During inference, an unseen visual stimulus image is encoded into a brain-informed feature \(\mathbf{f} \in \mathbb{R}^K\). We compute its exponentiated Pearson correlation with the reference samples to obtain an association vector \(\mathbf{s} \in \mathbb{R}^{1 \times N}\). The fMRI signal is then predicted as \(\hat{\mathbf{y}} = \mathbf{s} \mathbf{W}\).

Algorithm~\ref{alg:nifs} summarizes offline probe preparation, training, and inference. The probe set is shared across images, while each new image still requires VLM encoding before associative inference.

\textbf{Analysis.} As the final bridge in our framework, this module seamlessly connects the preceding stages. Reviewing the entire pipeline: the model establishes visual query probes grounded in brain-region priors, translates complex visual stimuli into a continuous semantic feature space \(\mathbf{f}\), and finally synthesizes high-dimensional fMRI signals \(\hat{\mathbf{y}}\) by aggregating associative priors from historical visual experiences. By leveraging global semantic context to reduce data dependency, this associative mechanism endows the model with strong few-shot learning and robust out-of-distribution generalization (Sec.~\ref{sec:fewshot_ood}). 
Overall, the module uses semantic relationships between visual stimuli and their associated fMRI responses to support fMRI synthesis, providing an interpretable, neurocognitively inspired approach to image-to-brain prediction.

\begin{algorithm}[t]
\caption{NIFS training and inference}
\label{alg:nifs}
\begin{algorithmic}[1]
\Require Brain regions \(\mathcal{R}\), LLM \(\mathcal{G}_L\), VLM \(\mathcal{G}_V\), regularization parameter \(\lambda\), reference images \(\{\mathbf{x}_i\}_{i=1}^{N}\), fMRI responses \(\mathbf{Y}\), and test image~\(\mathbf{x}\).
\item[\textbf{Prompts:}] Function decomposition~\(P_D\), probe formulation~\(P_F\), and VLM query~\(P_Q\).
\Ensure Predicted fMRI response \(\hat{\mathbf{y}}\).
\Statex \textbf{Offline Preparation}
\State \(\mathcal{F} \gets \mathcal{G}_L(\mathcal{R},P_D)\)
\State \(\mathcal{Q} \gets \mathcal{G}_L(\mathcal{F},P_F)\)
\Statex \textbf{Training}
\State \(\mathbf{f}_i \xleftarrow{\mathcal{G}_V,\,\mathcal{Q},\,P_Q} \mathbf{x}_i,\quad \forall i\) \hfill Eqs.~(3)--(4)
\State \(S_{ij} \gets \exp(\operatorname{Pear}(\mathbf{f}_i,\mathbf{f}_j)),\quad \forall i,j\)
\State \(\mathbf{W} \gets \arg\min_{\mathbf{W}} \mathcal{L}(\mathbf{W})\) \hfill Eq.~\eqref{eq:zhengzehua}
\Statex \textbf{Inference}
\State \(\mathbf{f} \xleftarrow{\mathcal{G}_V,\,\mathcal{Q},\,P_Q} \mathbf{x}\) \hfill Eqs.~(3)--(4)
\State \(s_i \gets \exp(\operatorname{Pear}(\mathbf{f},\mathbf{f}_i)),\quad \forall i\)
\State \(\hat{\mathbf{y}} \gets \mathbf{s}\mathbf{W}\)
\State \Return \(\hat{\mathbf{y}}\)
\end{algorithmic}
\end{algorithm}

\section{Experiments}
\subsection{Experimental Settings}

\begin{figure}[t]
\centering
\includegraphics[width=\columnwidth]{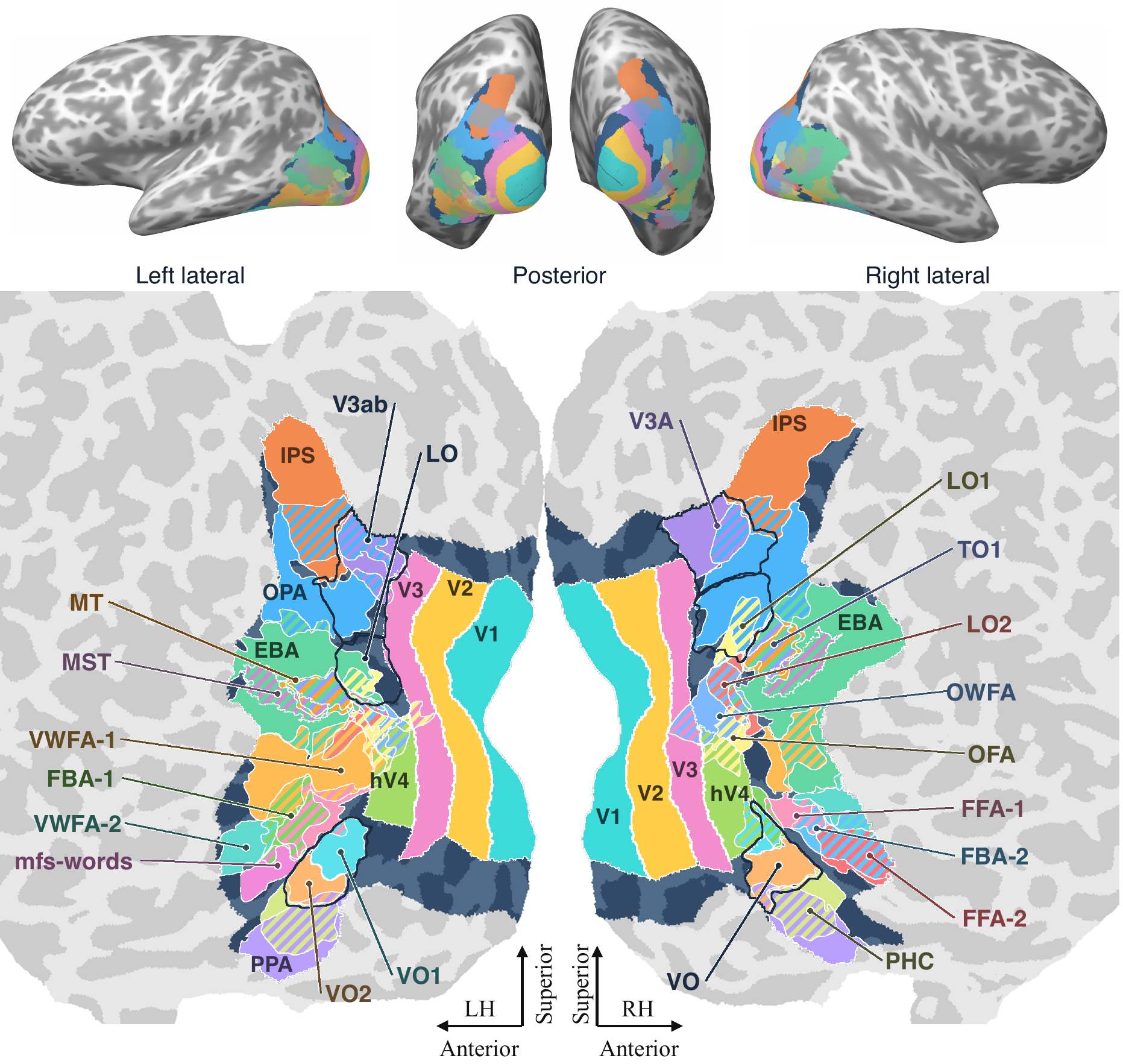}
\caption{\textbf{Visual ROIs in NSD Subject~1 on inflated (top) and flattened (bottom) cortical surfaces.} Non-gray regions represent the \textit{nsdgeneral} mask, with distinct colors indicating individual ROIs, diagonal stripes denoting overlaps, and dark blue marking the remaining mask.}
\label{fig:brain_roi_map}
\end{figure}

\textbf{Datasets.}
\label{sec:moreexperiment}\label{sec:appendix_exper}\label{sec:appendix_dataset}\label{sec:appendix_preprocess}
Following prior works \citep{chen2026beyond,bao2025mindsimulator,mai2025synbrain}, we evaluate on the Natural Scenes Dataset (NSD)~\citep{allen2022massive}, using four subjects (1, 2, 5, 7) with the standard 9,000/1,000 train-test split and the official \textit{nsdgeneral} ROI mask to focus on the visual cortex.
NSD includes eight participants scanned at 7T over 30--40 sessions; the selected four completed all sessions. COCO images~\citep{coco} are presented for 3 seconds each, with 750 trials per session, three repetitions per image, and 1,000 images shared across subjects. We use flattened 1.8-mm native-space voxels with single-trial beta weights estimated by GLMSingle~\citep{prince2022improving}, retaining approximately 13,000--16,000 voxels per subject within the mask.

Fig.~\ref{fig:brain_roi_map} illustrates the spatial distribution of the \textit{nsdgeneral} mask and its anatomical relationship with the 29 visual ROIs used for probe generation. 
The 29 visual ROIs include V1, V2, V3, hV4, V3ab, V3A, IPS, MT, MST, TO1, LO, LO1, LO2, VO, VO1, VO2, PHC, OWFA, VWFA-1, VWFA-2, mfs-words, OFA, FFA-1, FFA-2, EBA, FBA-1, FBA-2, OPA, and PPA, spanning early visual, dorsal, ventral, and category-selective processing. These ROIs provide functional priors for visual probe generation, whereas the \textit{nsdgeneral} mask defines the set of voxels used for fMRI synthesis and evaluation.

\begin{table*}[t]
\caption{\textbf{Quantitative comparison averaged across four subjects} (\textbf{bold}: best, \underline{underlined}: second best). Gray shading indicates supplementary low-level visual metrics. Voxel-level metrics assess fMRI prediction accuracy, high- and low-level semantic metrics evaluate conceptual meaning and pixel details, respectively.}
\label{tab:main_quantitative_results}
\centering
\setlength{\aboverulesep}{0pt}
\setlength{\belowrulesep}{0pt}
\tablebodyfont
\renewcommand{\arraystretch}{1.25}
\setlength{\tabcolsep}{0.8pt}
\begin{tabular*}{\linewidth}{@{\extracolsep{\fill}}>{\spaceskip=0.2em}l*{4}{c}!{\hspace{0.7pt}}c!{\hspace{0.7pt}}cc@{\extracolsep{0pt}\hspace{2\tabcolsep}}*{4}{>{\columncolor{gray!10}\color{black!80}}c}}
\toprule
\multirow{2}{*}[-0.55ex]{Method}\rule[-1.37ex]{0pt}{4.28ex} & \multicolumn{3}{c}{Voxel-Level} & \multicolumn{4}{c}{High-level Semantic} & \multicolumn{4}{>{\columncolor{gray!10}[2\tabcolsep][\tabcolsep]\color{black!80}}c}{Low-level Semantic} \\
\cmidrule(lr){2-4} \cmidrule(lr){5-8} \cmidrule(lr){9-12}
\rule[-1.37ex]{0pt}{4.28ex} & MSE\(\downarrow\) & Pearson\kern-0.04em\(\uparrow\) & Cosine\kern-0.04em\(\uparrow\) & Incep\kern-0.04em\(\uparrow\) & CLIP\kern-0.04em\(\uparrow\) & Eff\(\downarrow\) & SwAV\kern-0.04em\(\downarrow\) & PixCorr\kern-0.04em\(\uparrow\) & SSIM\kern-0.04em\(\uparrow\) & Alex(2)\kern-0.04em\(\uparrow\) & Alex(5)\kern-0.04em\(\uparrow\) \\
\midrule
\rule{0pt}{2.91ex}Linear Regression \citep{luo2023brain} & 0.353 & 0.323 & - & 90.2\% & 84.5\% & 0.750 & 0.417 & 0.186 & 0.271 & 86.1\% & 95.0\% \\
MindSimulator \citep{bao2025mindsimulator} & 0.385 & 0.357 & - & 93.1\% & 91.2\% & 0.689 & 0.391 & 0.201 & 0.298 & \underline{89.6\%} & \underline{96.8\%} \\
NRF \citep{chen2026beyond} & 0.345 & 0.358 & - & 92.1\% & 89.3\% & 0.706 & 0.400 & \textbf{0.261} & \textbf{0.371} & \textbf{91.6\%} & 96.3\% \\
\rule[-1.37ex]{0pt}{1.37ex}SynBrain \citep{mai2025synbrain} & \underline{0.139} & \underline{0.687} & \underline{0.739} & \underline{95.7\%} & \underline{94.3\%} & \underline{0.639} & \underline{0.362} & - & - & - & - \\
\midrule
\rule[-1.37ex]{0pt}{4.28ex}\textbf{NIFS (Ours)} & \textbf{0.129} & \textbf{0.694} & \textbf{0.746} & \textbf{98.4\%} & \textbf{98.2\%} & \textbf{0.560} & \textbf{0.324} & \underline{0.243} & \underline{0.303} & \textbf{91.6\%} & \textbf{98.3\%} \\
\bottomrule
\end{tabular*}
\end{table*}

\begin{figure*}[t]
\centering
\includegraphics[width=\textwidth]{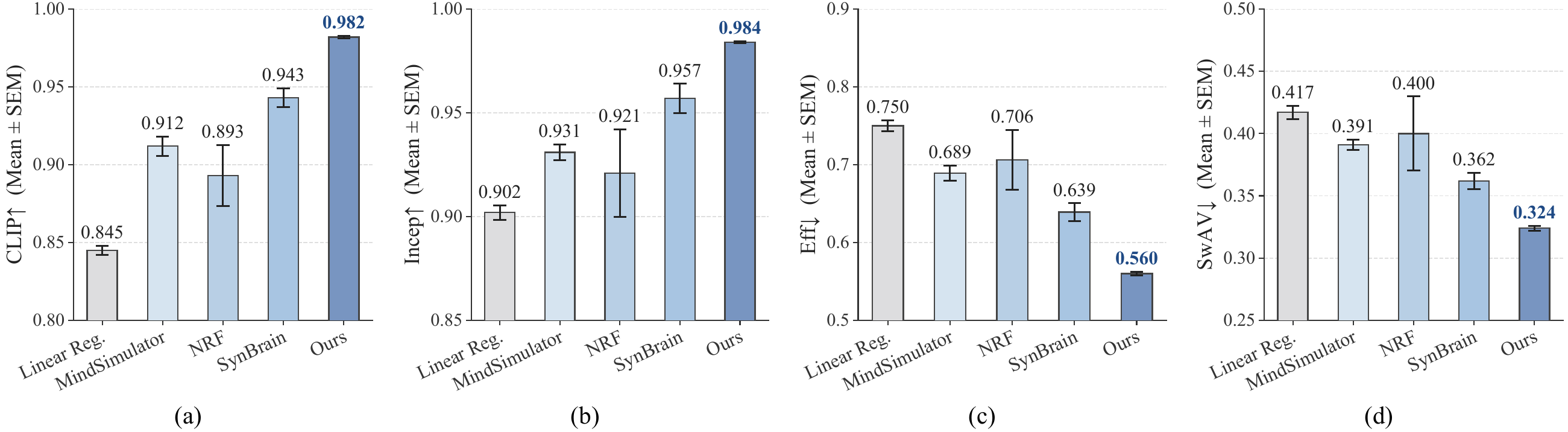}
\caption{ \textbf{Cross-subject performance on high-level semantic metrics:} \textbf{(a)} CLIP, \textbf{(b)} Inception, \textbf{(c)} EfficientNet-B1 (Eff), and \textbf{(d)} SwAV. Bars show the mean across four subjects, with error bars indicating the standard error of the mean (SEM). Higher values are better for CLIP and Inception, while lower values are better for Eff and SwAV.}
\label{fig:sup_mean_sem}
\end{figure*}

\textbf{Evaluation Metrics.}
\label{sec:appendix_metrics}
We evaluate performance at both the voxel and semantic levels. At the voxel level, we compare predicted fMRI responses with ground-truth responses using Pearson correlation, mean squared error (MSE), and cosine similarity. Following prior work~\citep{bao2025mindsimulator,mai2025synbrain,chen2026beyond}, we reconstruct images from the predicted fMRI responses using MindEye2~\citep{scotti2024mindeye2}. We evaluate the reconstructed images using four high-level and four low-level metrics. The high-level metrics are Inception, CLIP, EfficientNet-B1 (Eff), and SwAV. The low-level metrics are PixCorr, SSIM, Alex(2), and Alex(5). PixCorr and SSIM measure pixel correlation and structural similarity, respectively. Alex(2), Alex(5), Inception, and CLIP measure two-way identification accuracy against a random alternative using features from AlexNet layers 2 and 5, InceptionV3's final pooling layer, and CLIP ViT-L/14's final layer, respectively. Eff and SwAV measure mean correlation distances in the feature spaces of EfficientNet-B1 and SwAV-ResNet50, respectively.

\textbf{Baselines and Implementation Details.}
We compare two paradigms: regression-based methods including naive linear regression \citep{luo2023brain} and NRF \citep{chen2026beyond}; generative approaches, including MindSimulator \citep{bao2025mindsimulator} and SynBrain \citep{mai2025synbrain}.
We employ Gemini3.1-Pro~\citep{gemini} to serve as LLM (\(\mathcal{G}_L\)) and Qwen3-VL~\citep{bai2025qwen3} as VLM (\(\mathcal{G}_V\)). The \(\lambda\) in Eq.~\ref{eq:zhengzehua} is set to 1 via cross validation. Our model is implemented on an NVIDIA RTX 4090 GPU. The time and memory costs are detailed in Sec.~\ref{sec:integrated_cost}.

\begin{table*}[t]
\centering
\caption{\textbf{Subject-specific performance of NIFS on Subjects 1, 2, 5, and 7, along with the average results.}}
\label{tab:appendix_detailed_results}
\tablebodyfont
\begin{tabular*}{\linewidth}{@{\extracolsep{\fill}}l*{11}{@{}c}@{}}
\toprule
\multirow{2}{*}{Subject} & \multicolumn{3}{c}{Voxel-Level} & \multicolumn{4}{c}{High-level Semantic} & \multicolumn{4}{c}{Low-level Semantic} \\
\cmidrule(lr){2-4} \cmidrule(lr){5-8} \cmidrule(lr){9-12}
& MSE\(\downarrow\) & Pearson\(\uparrow\) & Cosine\(\uparrow\) & Incep\(\uparrow\) & CLIP\(\uparrow\) & Eff\(\downarrow\) & SwAV\(\downarrow\) & PixCorr\(\uparrow\) & SSIM\(\uparrow\) & Alex(2)\(\uparrow\) & Alex(5)\(\uparrow\) \\
\midrule
Subject 1 & 0.075 & 0.717 & 0.771 & 98.3\% & 98.3\% & 0.562 & 0.325 & 0.247 & 0.292 & 91.7\% & 98.2\% \\
Subject 2 & 0.132 & 0.658 & 0.710 & 98.4\% & 98.1\% & 0.566 & 0.328 & 0.233 & 0.293 & 90.7\% & 98.2\% \\
Subject 5 & 0.177 & 0.739 & 0.795 & 98.5\% & 98.4\% & 0.554 & 0.319 & 0.252 & 0.318 & 92.2\% & 98.3\% \\
Subject 7 & 0.132 & 0.664 & 0.710 & 98.3\% & 98.1\% & 0.559 & 0.322 & 0.239 & 0.308 & 91.6\% & 98.4\% \\
\midrule
Average & 0.129 & 0.694 & 0.746 & 98.4\% & 98.2\% & 0.560 & 0.324 & 0.243 & 0.303 & 91.6\% & 98.3\% \\
\botrule
\end{tabular*}
\end{table*}

\begin{figure*}[t]
    \centering
    \includegraphics[width=0.95\textwidth]{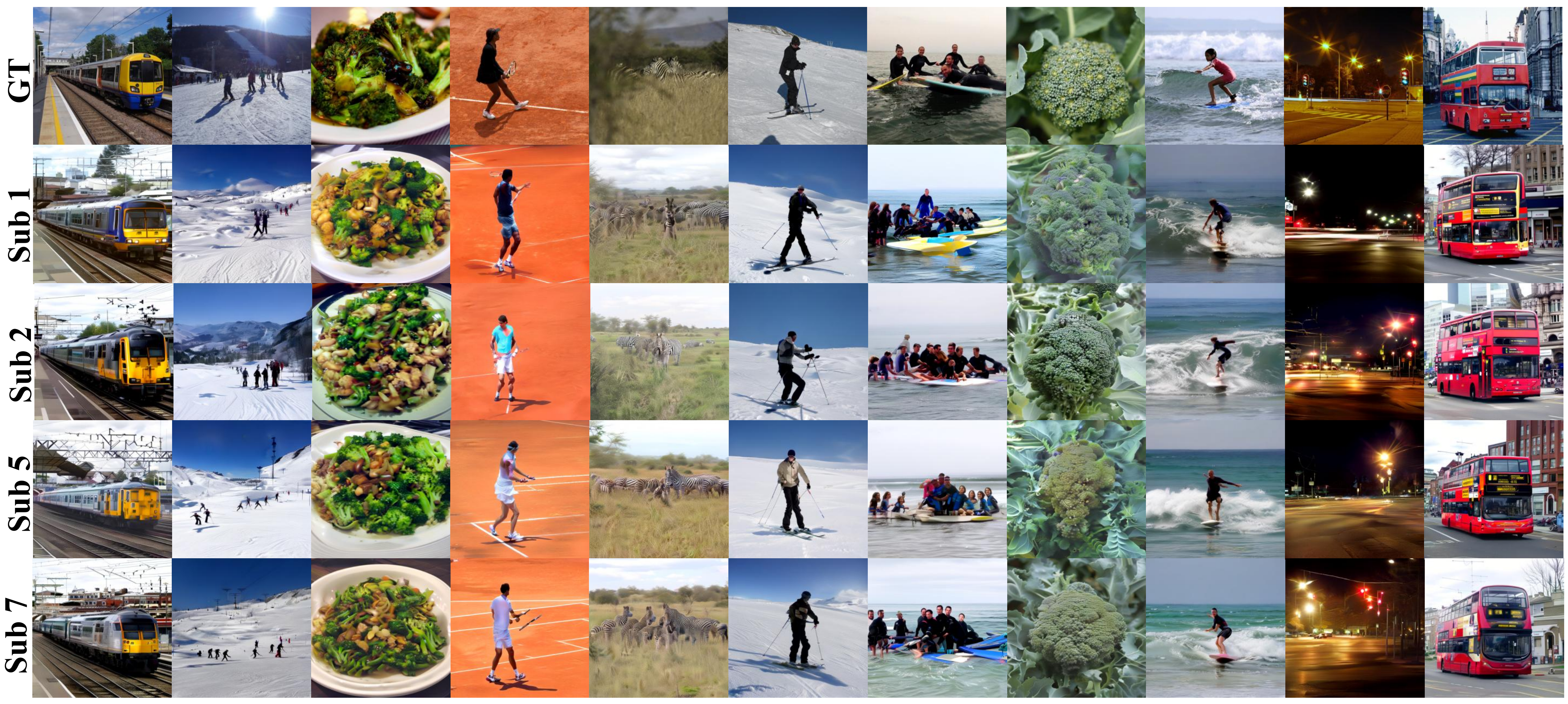}
    \caption{\textbf{Visual comparison of image reconstructions from synthesized fMRI across Subjects 1, 2, 5, and 7.} The top row shows the original stimuli, followed by reconstructions for each subject. The reconstructions preserve the main objects, colors, and global layouts across subjects despite minor variations in visual details.}
    \label{fig:figure_subject1257}
\end{figure*}

\subsection{Main Results}
\label{sec:integrated_subjects}

\textbf{Quantitative Results.}
Tab.~\ref{tab:main_quantitative_results} compares NIFS with state-of-the-art methods using results averaged across four subjects. 
Fig.~\ref{fig:sup_mean_sem} shows the mean and standard error for each high-level metric.
At the voxel level, NIFS achieves the lowest MSE (0.129), approximately 7.2\% lower than that of SynBrain (0.139). It also achieves the highest Pearson correlation (0.694) and cosine similarity (0.746), indicating closer agreement between synthesized and ground-truth fMRI responses.

We emphasize high-level metrics when evaluating semantic fidelity~\citep{braincognizer}, as images with distinct semantic content may share similar low-level visual features, such as color and texture~\citep{neuropictor}. NIFS achieves the highest CLIP and Inception scores, exceeding SynBrain by 3.9 and 2.7 percentage points, respectively. It also achieves the lowest Eff and SwAV distances, indicating closer semantic alignment between reconstructed images and original stimuli across different feature spaces. As shown in Fig.~\ref{fig:sup_mean_sem}, NIFS further exhibits the smallest standard error of the mean (SEM) across all four metrics, suggesting more consistent semantic performance across subjects.

We also assess the preservation of visual details using four low-level metrics. NIFS ties with NRF for the highest identification accuracy on Alex(2) (91.6\%) and achieves the highest accuracy on Alex(5) (98.3\%), outperforming NRF by 2.0 percentage points. These results suggest that NIFS preserves discriminative visual information across different layers of AlexNet, complementing its strong performance on high-level semantic metrics.

The subject-specific results in Tab.~\ref{tab:appendix_detailed_results} further show that NIFS maintains strong semantic performance across Subjects 1, 2, 5, and 7. CLIP scores range from 98.1\% to 98.4\%, while Pearson correlations range from 0.658 to 0.739, indicating greater variation in voxel-level fidelity. 
Together with the VLM ablations in Tab.~\ref{tab:ablation2}, these findings support the effectiveness of the probe-based semantic representation beyond the use of pretrained visual features alone.

\begin{figure*}[t]
    \centering
    \includegraphics[width=\textwidth]{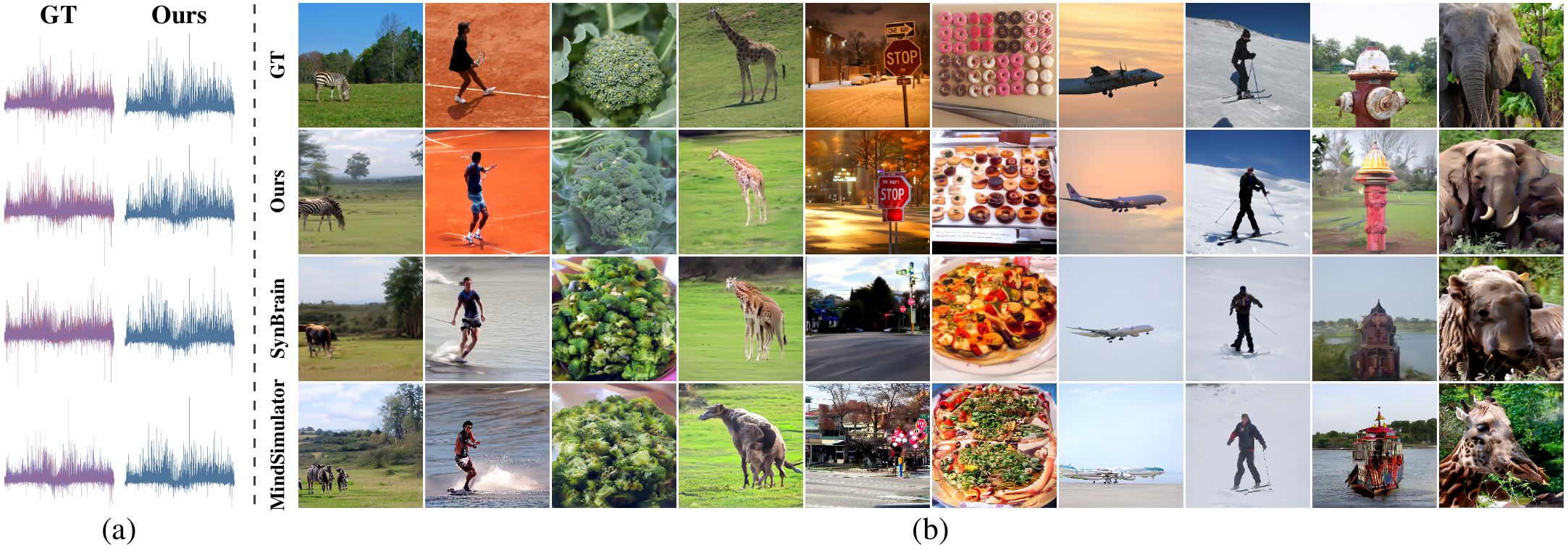}
    \caption{\textbf{Qualitative visualization.} \textbf{(a)} Visualization of synthesized fMRI signals. NIFS and GT exhibit high similarity in magnitude and global trends.
    \textbf{(b)} Comparison of decoded images from synthesized fMRI. NIFS outperforms baselines in semantic alignment and structural clarity.}
    \label{fig:figure_rec}
\end{figure*}

\begin{table*}[t]
\centering
\caption{\textbf{Ablation study on architectural components.} Due to inter-module coupling, we replace key components with alternative designs (\textcolor{gray}{Gray} text) rather than removing them to assess their effectiveness. ``w/o Brain-Region Specificity'' replaces brain region prior probes with ``Random'' probes, ``w/o Soft Encoding'' replaces continuous activation with 0/1 ``Hard'' coding, and ``w/o Assoc. Synthesis'' removes the association mechanism for ``Linear'' fitting.}
\label{tab:component_ablation}
\resizebox{\textwidth}{!}{
\setlength{\tabcolsep}{2pt}
\begin{tabular}{lcccccccccccccc}
\toprule
\multirow{2}{*}{Architecture} & \multicolumn{3}{c}{Modules} & \multicolumn{3}{c}{Voxel-Level} & \multicolumn{4}{c}{High-level Semantic} & \multicolumn{4}{c}{Low-level Semantic} \\
\cmidrule(lr){2-4}  \cmidrule(lr){5-7} \cmidrule(lr){8-11} \cmidrule(lr){12-15}
 & Probes & Encoding & Synthesis & MSE\(\downarrow\) & Pearson\(\uparrow\) & Cosine\(\uparrow\) & Incep\(\uparrow\) & CLIP\(\uparrow\) & Eff\(\downarrow\) & SwAV\(\downarrow\) & PixCorr\(\uparrow\) & SSIM\(\uparrow\) & Alex(2)\(\uparrow\) & Alex(5)\(\uparrow\) \\
\midrule
w/o Brain-Region Specificity & \textcolor{gray}{Random} & Soft & Assoc.       & 0.078 & 0.705 & 0.762 & 97.4\% & 97.3\% & 0.601 & 0.367 & 0.191 & 0.267 & 83.9\% & 94.6\% \\
w/o Soft Encoding & Priors & \textcolor{gray}{Hard} & Assoc.     & 0.077 & 0.711 & 0.766 & 97.8\% & 97.6\% & 0.588 & 0.344 & 0.203 & 0.277 & 88.3\% & 96.7\% \\
w/o Assoc. Synthesis & Priors & Soft & \textcolor{gray}{Linear}      & 0.076 & 0.713 & 0.768 & 98.1\% & 97.8\% & 0.574 & 0.333 & 0.238 & 0.291 & 91.3\% & 98.1\% \\
NIFS (Full model)  & Priors & Soft & Assoc.           & 0.075 & 0.717 & 0.771 & 98.3\% & 98.3\% & 0.562 & 0.325 & 0.247 & 0.292 & 91.7\% & 98.2\% \\
\bottomrule
\end{tabular}
}
\end{table*}

\textbf{Qualitative Results.}
Fig.~\ref{fig:figure_subject1257} shows reconstructions from fMRI responses synthesized by NIFS for all four subjects. The reconstructed images consistently preserve the main objects, dominant colors, and global layouts of the original stimuli across subjects. For example, the reconstructions in column 9 consistently depict a surfer riding a wave, despite variations in body posture and wave shape. Similarly, the red double-decker bus in column 11 remains clearly recognizable across all subjects, although its appearance and surrounding buildings exhibit subtle differences. These observations are consistent with the quantitative results in Tab.~\ref{tab:appendix_detailed_results}, demonstrating that NIFS maintains high semantic fidelity across subjects while allowing for individual variations in fine-grained visual details.

Fig.~\ref{fig:figure_rec} provides qualitative comparisons of synthesized fMRI signals and their corresponding image reconstructions. As shown in Fig.~\ref{fig:figure_rec}(a), NIFS closely matches the ground-truth fMRI responses in magnitude and overall response patterns, complementing the voxel-level quantitative results. Fig.~\ref{fig:figure_rec}(b) further demonstrates that NIFS preserves the semantic content and spatial structure of the original stimuli across diverse visual categories. For example, NIFS successfully captures the zebra in column 1, the fine-grained texture of the broccoli in column 3, and the stop sign in column 5. It also preserves the distinctive appearance of the fire hydrant in column 9 and the elephant in column 10, whereas the baseline methods exhibit noticeable semantic deviations in these examples.

\subsection{Ablation Study} \label{sec:experiments_ablation}
We perform ablation studies on Subject 1 as a representative subject. We analyze module effectiveness, the choice of VLM and similarity metric, as well as the effects of feature dimensionality.

\begin{figure*}[t]
\centering
\includegraphics[width=\textwidth]{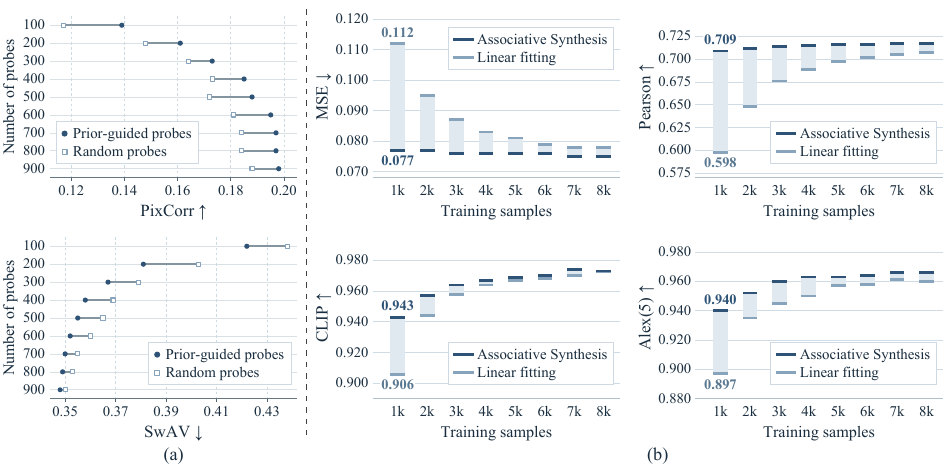}
\caption{\textbf{Effects of brain-region priors and associative synthesis.} \textbf{(a)} PixCorr and SwAV for prior-guided and random probes across different probe counts (100--900). \textbf{(b)} Associative synthesis versus linear fitting with 1k--8k training samples. Shaded bars indicate absolute performance gaps.}
\label{fig:module_ablation}
\end{figure*}

\textbf{Module Effectiveness.}
Our modules' effectiveness is shown by comparison with alternatives.
Neuro-Inspired Probe Generation constructs a biologically grounded space. Replacing brain-region prior probes with random visual concept probes (w/o Brain-Region Specificity) removes alignment with brain functions, weakening detail capture and causing drops in low-level (Alex(2): 91.7\% to 83.9\%) and high-level (CLIP: 98.3\% to 97.3\%) performance.
Moreover, brain-region priors expand the semantic coverage of probes to include descriptions beyond general semantics, such as low-level captions.
To further investigate the effectiveness of brain-region priors, we compare prior-guided and randomly generated probes across varying probe counts from 100 to 900. 
As shown in Fig.~\ref{fig:module_ablation}(a), prior-guided probes consistently outperform random probes in both low-level and high-level metrics, achieving relative improvements of up to 18.80\% in PixCorr and 5.46\% in SwAV.
Notably, 400 prior-guided probes outperform 600 random probes on both metrics, suggesting that brain-region priors enable more efficient visual representations with fewer probes.

Brain-informed Encoding models smooth neural firing using continuous confidence, forming a continuous semantic manifold with clearly separated concept clusters. Replacing soft encoding with 0/1 hard encoding (w/o Soft Encoding) disrupts this continuity, reducing voxel-level Pearson correlation to 0.711 and Alex(2) to 88.3\%.
Beyond semantic coherence, this brain-informed space is also neurologically grounded, as evidenced by its alignment with brain activation in the interpretability analysis (Sec.~\ref{sec:experiments_interpretability}).

Associative Synthesis bridges the modality gap using prior visual experience. Removing it degrades performance (e.g., Pearson drops to 0.713). Besides, NIFS achieves efficient synthesis with 425M trainable parameters (87\% of SynBrain) while surpassing its semantic performance.
To further investigate the effectiveness of Associative
Synthesis under limited-data settings, we compare it with linear fitting across varying training-set sizes.
As shown in Fig.~\ref{fig:module_ablation}(b), the performance gap generally widens as the training set becomes smaller, particularly for voxel-level prediction.
With only 1k training samples, Associative Synthesis reduces MSE
by 31.25\% and improves Pearson correlation by 18.56\%, while
also improving CLIP and Alex(5) by 4.08\% and 4.79\%, respectively. These results suggest that leveraging inter-sample semantic relationships improves the data efficiency of fMRI synthesis.

In summary, the Neuro-Inspired Probe Generation provides the semantic direction, the Brain-Informed Encoding extracts brain-aligned visual representations, and the Associative Synthesis achieves efficient fMRI prediction. All three are complementary and essential for high-fidelity fMRI synthesis.

\begin{table*}[t]
\centering
\caption{\textbf{Ablation study on the choice of VLMs and association metrics in fMRI synthesis.}}
\label{tab:ablation2}
\tablebodyfont
\setlength{\tabcolsep}{0pt}
\begin{tabular*}{\linewidth}{@{\extracolsep{\fill}}cl*{8}{c}@{}}
\toprule
\multicolumn{2}{c}{\multirow{2}{*}[-2.4bp]{Metric}} & \multicolumn{4}{c}{VLM backbones} & \multicolumn{4}{c}{Associative metrics} \\
\cmidrule(lr){3-6} \cmidrule(lr){7-10}
& & SmolVLM\,(0.5B) & BLIP-2\,(2.7B) & Qwen3-VL\,(2B) & Qwen3-VL\,(8B) & L1 & L2 & Cosine & Pearson \\
\midrule
\multirow{3}{*}{\makecell[c]{Voxel\\level}} & MSE\(\downarrow\) & 0.076 & \textbf{0.075} & \textbf{0.075} & \textbf{0.075} & \textbf{0.074} & 0.075 & 0.075 & 0.075 \\
& Pearson\(\uparrow\) & 0.711 & 0.716 & 0.717 & \textbf{0.719} & \textbf{0.721} & 0.719 & 0.719 & 0.717 \\
& Cosine\(\uparrow\) & 0.767 & 0.770 & 0.771 & \textbf{0.772} & \textbf{0.773} & 0.772 & 0.772 & 0.771 \\
\cmidrule(lr){1-2} \cmidrule(lr){3-6} \cmidrule(lr){7-10}
\multirow{4}{*}{\makecell[c]{High-level\\semantic}} & Incep\(\uparrow\) & 97.7\% & 98.3\% & 98.3\% & \textbf{98.4\%} & 98.2\% & 98.2\% & 98.1\% & \textbf{98.3\%} \\
& CLIP\(\uparrow\) & 97.7\% & 98.0\% & \textbf{98.3\%} & \textbf{98.3\%} & 98.2\% & \textbf{98.3\%} & \textbf{98.3\%} & \textbf{98.3\%} \\
& Eff\(\downarrow\) & 0.579 & 0.576 & 0.562 & \textbf{0.561} & 0.567 & 0.565 & 0.565 & \textbf{0.562} \\
& SwAV\(\downarrow\) & 0.338 & 0.343 & 0.325 & \textbf{0.324} & 0.330 & 0.327 & 0.326 & \textbf{0.325} \\
\botrule
\end{tabular*}
\end{table*}

\begin{figure*}[t]
\centering
\includegraphics[width=\textwidth]{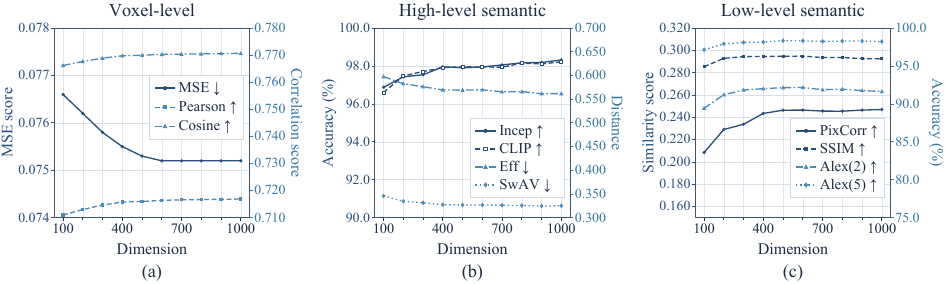}
\caption{ \textbf{Effect of brain-informed feature dimensionality on (a) voxel-level metrics, (b) high-level semantic metrics, and (c) low-level semantic metrics.} The feature dimension varies from 100 to 1000. Arrows indicate whether higher (\(\uparrow\)) or lower (\(\downarrow\)) values represent better performance.}
\label{fig:dimension_analysis}
\end{figure*}

\textbf{Effect of VLM Backbones.} 
Tab.~\ref{tab:ablation2} evaluates the impact of different VLM backbones on the construction of the brain-informed semantic space and the resulting fMRI synthesis performance. Even with a lightweight backbone such as SmolVLM-0.5B, NIFS achieves competitive performance, with a voxel-level Pearson correlation of 0.711 and a CLIP score of 97.7\%. These results suggest that the effectiveness of NIFS largely stems from its prior-guided architecture, with limited dependence on the scale of the VLM backbone. Although larger models such as Qwen3-VL-8B yield further improvements in most metrics, the performance gains remain relatively modest across different model sizes. In particular, Qwen3-VL-2B achieves the same MSE and CLIP scores as its 8B counterpart while requiring substantially fewer parameters. We therefore adopt Qwen3-VL-2B as the default backbone to balance synthesis performance and computational efficiency.

\begin{figure*}[t]
\centering
\includegraphics[width=\textwidth]{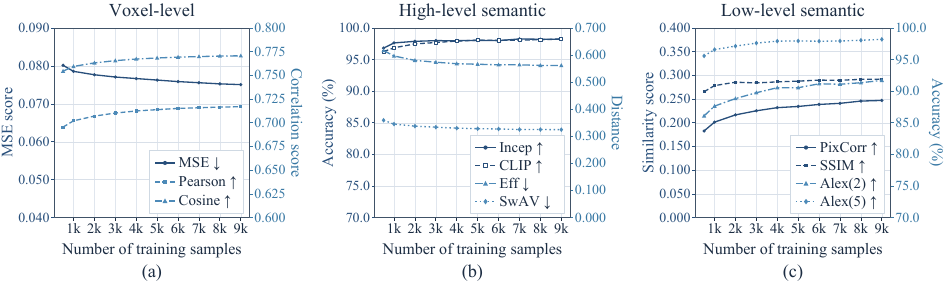}
\caption{\textbf{Effect of training sample size on NIFS performance.} (a), (b), and (c) show voxel-level, high-level semantic, and low-level semantic metrics, respectively.}
\label{fig:sample_size_analysis}
\end{figure*}

\textbf{Effect of Association Metrics.} 
Tab.~\ref{tab:ablation2} evaluates the impact of four association metrics, including L1, L2, Cosine, and Pearson, on the performance of Associative Synthesis. All four metrics achieve competitive results across voxel-level and high-level semantic evaluations, demonstrating the robustness of the module to the choice of association metric. Pearson achieves the best or joint-best performance across all high-level semantic metrics. By capturing relative activation patterns across semantic probes, Pearson facilitates the identification of semantic associations between stimuli. We therefore adopt Pearson correlation as the default association metric to prioritize semantic fidelity in fMRI synthesis.

\textbf{Impact of Brain-informed Space Dimensionality.}
\label{sec:moreanalysis}\label{sec:appendix_dim_analysis}
Fig.~\ref{fig:dimension_analysis}(a) shows that increasing space dimensionality (100--1,000) improves voxel-level performance until saturation, with high- and low-level semantic metrics following the same trend (Fig.~\ref{fig:dimension_analysis}(b,c)). 
Performance improves as the dimensionality increases from 100 to 400, but gains diminish beyond approximately 400--500 dimensions, indicating that semantics are captured in a compact subspace. Nevertheless, we retain all 1,127 probes to ensure semantic coverage and support vision-brain alignment.
This choice supports broader functional coverage and probe-wise interpretation, rather than implying that all dimensions are necessary for peak decoding performance.

Notably, our 1,127-dimensional space contrasts sharply with recent SOTA methods with high-dimensional features (e.g., 197,376 in MindSimulator, 425,984 in SynBrain, and 301,568 in NRF). This corresponds to only about 0.26\%--0.57\% of their dimensionality, yet achieves competitive performance. These results show that disentangled representations can replace high-dimensional mappings, substantially reducing cost while promoting more human-like semantic alignment.

\begin{table}[t]
\caption{\textbf{Robustness to attribute selection and prompt wording.} Results are reported as mean $\pm$ standard deviation across three attribute subsets (800 attributes each) and three prompt variants, respectively.}
\centering
\label{tab:attribute_prompt_robustness}
\setlength{\tabcolsep}{3pt}
\begin{tabular*}{\columnwidth}{@{\extracolsep{\fill}}clcc@{}}
\toprule
\multicolumn{2}{c}{Metric}
& \makecell{Attribute\\Selection}
& \makecell{Prompt\\Wording} \\
\midrule
\multirow{3}{*}{\makecell{Voxel\\level}}
& MSE$\downarrow$     & $0.075 \pm 0.000$ & $0.075 \pm 0.000$ \\
& Pearson$\uparrow$   & $0.717 \pm 0.000$ & $0.717 \pm 0.000$ \\
& Cosine$\uparrow$    & $0.771 \pm 0.000$ & $0.771 \pm 0.000$ \\
\midrule
\multirow{4}{*}{\makecell{High\\level}}
& Incep$\uparrow$     & $0.982 \pm 0.001$ & $0.983 \pm 0.001$ \\
& CLIP$\uparrow$      & $0.976 \pm 0.001$ & $0.977 \pm 0.001$ \\
& Eff$\downarrow$     & $0.548 \pm 0.000$ & $0.542 \pm 0.001$ \\
& SwAV$\downarrow$    & $0.326 \pm 0.001$ & $0.323 \pm 0.000$ \\
\midrule
\multirow{4}{*}{\makecell{Low\\level}}
& PixCorr$\uparrow$   & $0.247 \pm 0.001$ & $0.254 \pm 0.001$ \\
& SSIM$\uparrow$      & $0.332 \pm 0.001$ & $0.334 \pm 0.001$ \\
& Alex(2)$\uparrow$   & $0.931 \pm 0.001$ & $0.934 \pm 0.000$ \\
& Alex(5)$\uparrow$   & $0.982 \pm 0.001$ & $0.984 \pm 0.001$ \\
\bottomrule
\end{tabular*}
\end{table}

\textbf{Robustness to Attribute Selection and Prompt Wording.}
To assess the robustness of NIFS to variations in probe construction, we investigate the effects of attribute selection and prompt wording on Subject 1. Specifically, we construct three subsets of 800 attributes from a pool of 1,127 attributes while maintaining identical attribute counts per brain region across subsets. Each pair of subsets shares only 473 attributes, corresponding to the minimum possible overlap. We further evaluate the original prompt and two variants generated through synonym substitutions. As shown in Tab.~\ref{tab:attribute_prompt_robustness}, NIFS exhibits minimal performance variation across both experimental settings, with standard deviations below 0.002 across all evaluation metrics. These results suggest that NIFS maintains consistent performance across different attribute compositions and prompt formulations.

\subsection{Performance under data-scarce settings}
\label{sec:fewshot_ood}

\begin{figure*}[t]
\centering
\includegraphics[width=\textwidth]{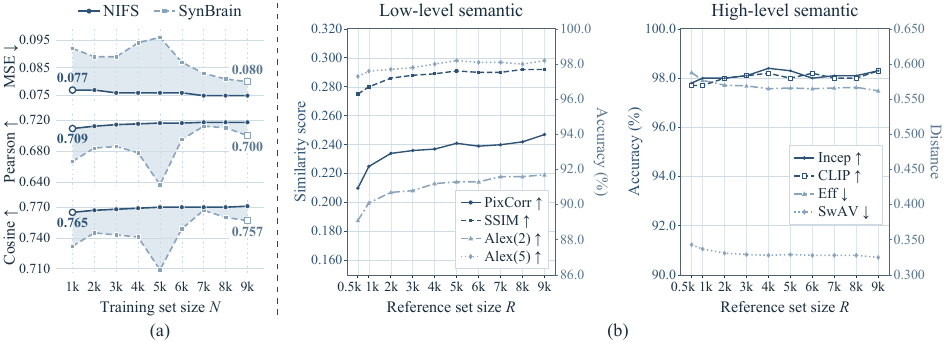}
\caption{(a) \textbf{Comparison of NIFS and SynBrain} on voxel-level metrics across training-set sizes. (b) \textbf{Effect of reference-set size} on the low- and high-level semantic performance of NIFS.}
\label{fig:data_efficiency_comparison}
\end{figure*}

\begin{table*}[tb]
\centering
\caption{\textbf{Detailed performance on Subjects 1, 2, 5, and 7, along with the average results under the 1-hour setting.} The metrics are categorized into voxel-level, high-level semantic, and low-level semantic evaluations.}
\label{tab:1h_detailed_results}
\tablebodyfont
\begin{tabular*}{\linewidth}{@{\extracolsep{\fill}}l*{11}{@{}c}@{}}
\toprule
\multirow{2}{*}{Subject} & \multicolumn{3}{c}{Voxel-Level} & \multicolumn{4}{c}{High-level Semantic} & \multicolumn{4}{c}{Low-level Semantic} \\
\cmidrule(lr){2-4} \cmidrule(lr){5-8} \cmidrule(lr){9-12}
& MSE\(\downarrow\) & Pearson\(\uparrow\) & Cosine\(\uparrow\) & Incep\(\uparrow\) & CLIP\(\uparrow\) & Eff\(\downarrow\) & SwAV\(\downarrow\) & PixCorr\(\uparrow\) & SSIM\(\uparrow\) & Alex(2)\(\uparrow\) & Alex(5)\(\uparrow\) \\
\midrule
Subject 1 & 0.089 & 0.664 & 0.731 & 93.9\% & 93.4\% & 0.673 & 0.395 & 0.146 & 0.226 & 81.2\% & 93.3\% \\
Subject 2 & 0.152 & 0.611 & 0.671 & 93.7\% & 92.6\% & 0.680 & 0.405 & 0.135 & 0.239 & 79.3\% & 92.2\% \\
Subject 5 & 0.209 & 0.693 & 0.760 & 94.3\% & 94.0\% & 0.658 & 0.382 & 0.158 & 0.276 & 82.2\% & 93.6\% \\
Subject 7 & 0.146 & 0.626 & 0.676 & 93.4\% & 93.6\% & 0.680 & 0.396 & 0.159 & 0.257 & 80.8\% & 92.8\% \\
\midrule
Average & 0.149 & 0.649 & 0.710 & 93.8\% & 93.4\% & 0.672 & 0.394 & 0.149 & 0.249 & 80.9\% & 93.0\% \\
\botrule
\end{tabular*}
\end{table*}

\textbf{Impact of Training Sample Size.}
\label{sec:appendix_sample_analysis}
Fig.~\ref{fig:sample_size_analysis} shows how the number of training samples affects NIFS performance across voxel-level, high-level semantic, and low-level semantic metrics.
Performance improves rapidly at first, reaches competitive levels with 2k--3k samples, and generally shows diminishing gains beyond approximately 5k.
These trends are consistent with the data efficiency of our brain-informed space. Compared with high-dimensional entangled representations ($>300{,}000$ dimensions), the 1,127-dimensional space provides structured cognitive attributes for learning the mapping to fMRI under limited paired data.
To further evaluate the data efficiency of NIFS, we compare it with SynBrain as the training-set size \(N\) varies from 1k to 9k. As shown in Fig.~\ref{fig:data_efficiency_comparison}(a), NIFS outperforms SynBrain on all three voxel-level metrics at every evaluated training-set size.
Notably, with only 1k training samples, NIFS achieves an MSE of 0.077, a Pearson correlation of 0.709, and a cosine similarity of 0.765, surpassing SynBrain trained with 9k samples (0.080, 0.700, and 0.757, respectively). Moreover, NIFS exhibits smaller performance fluctuations across different training-set sizes. These results further demonstrate the data efficiency of NIFS and its robustness to variations in training data availability.

\begin{figure}[t]
\centering
\includegraphics[width=0.8\columnwidth]{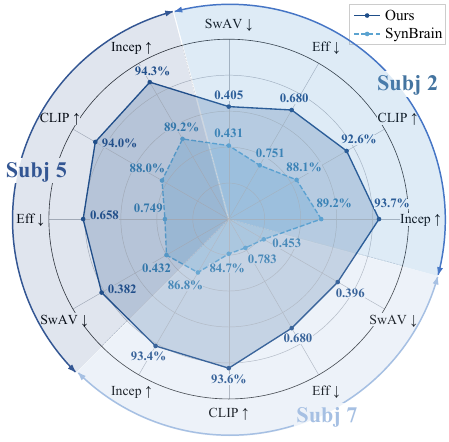}
\caption{\textbf{Comparison with SynBrain under the 1-hour setting on Subjects 2, 5, and 7.} NIFS (Ours) uses only one hour of fMRI data from the target subject, whereas SynBrain is pretrained on 40 hours of data from Subject~1 and fine-tuned on one hour of data from the target subject.}
\label{fig:one_hour_comparison}
\end{figure}

\begin{table*}[t]
\centering
\caption{\textbf{Out-of-distribution generalization performance on the seen COCO dataset and the unseen VOC2012 dataset using the model trained on Subject 1.}}
\label{tab:out_of_distribution}
\tablebodyfont
\begin{tabular*}{\linewidth}{@{\extracolsep{\fill}}l*{8}{@{}c}@{}}
\toprule
\multirow{2}{*}[-2.4bp]{Dataset} & \multicolumn{4}{c}{High-level Semantic} & \multicolumn{4}{c}{Low-level Semantic} \\
\cmidrule(lr){2-5} \cmidrule(lr){6-9}
& Incep\(\uparrow\) & CLIP\(\uparrow\) & Eff\(\downarrow\) & SwAV\(\downarrow\) & PixCorr\(\uparrow\) & SSIM\(\uparrow\) & Alex(2)\(\uparrow\) & Alex(5)\(\uparrow\) \\
\midrule
COCO (NSD, seen) & 98.3\% & 98.3\% & 0.562 & 0.325 & 0.247 & 0.292 & 91.7\% & 98.2\% \\
VOC2012 (unseen) & 95.4\% & 95.8\% & 0.654 & 0.373 & 0.231 & 0.271 & 88.0\% & 96.9\% \\
\botrule
\end{tabular*}
\end{table*}

\textbf{Robustness in 1-Hour Few-Shot Setting.}
To evaluate robustness under severe data scarcity, we assess NIFS using only one hour of subject-specific fMRI data. 
Fig.~\ref{fig:one_hour_comparison} compares NIFS with SynBrain across four high-level semantic metrics on Subjects~2, 5, and~7.
We use the results reported in SynBrain~\cite{mai2025synbrain}, which relies on 40 hours of pretraining data from Subject 1 followed by one hour of fine-tuning on each target subject. In contrast, NIFS requires only one hour of target-subject data, without any cross-subject fMRI pretraining. Despite this substantially lower data requirement, NIFS consistently outperforms SynBrain across all evaluated high-level semantic metrics.

Detailed results of NIFS under the 1-hour setting across all four subjects are provided in Tab.~\ref{tab:1h_detailed_results}. Across all four subjects, NIFS achieves an average Pearson correlation of 0.649, an Inception score of 93.8\%, and a CLIP score of 93.4\%. These results demonstrate the effectiveness of our compact, neurocognitive prior-guided representation for fMRI synthesis from limited subject-specific data.

\textbf{Out-of-Distribution Generalization.}
\label{sec:appendix_ood}
To investigate the generalization ability of NIFS beyond the training distribution, we evaluate the model trained on Subject 1 using the unseen VOC2012 validation set~\citep{pascal-voc-2012}. Since VOC2012 lacks ground-truth fMRI responses, we assess generalization through downstream image-decoding fidelity. As shown in Tab.~\ref{tab:out_of_distribution}, NIFS achieves Inception and CLIP scores of 95.4\% and 95.8\% on VOC2012, respectively, compared with 98.3\% for both metrics on COCO. Despite the distribution shift, NIFS maintains strong semantic fidelity, with performance decreases of only 2.9 and 2.5 percentage points, respectively. These results suggest that the proposed probe-based representation captures transferable visual semantics that generalize beyond the training dataset.

\label{sec:appendix_vlm_cost}
\begin{table}[t]
\centering
\caption{\textbf{VLM feature-extraction cost for one image with 1,127 probes on an NVIDIA RTX 4090 GPU.} Memory denotes peak allocated GPU memory.}
\label{tab:vlm_inference_cost}
\setlength{\tabcolsep}{2pt}
\begin{tabular*}{\columnwidth}{@{\extracolsep{\fill}}lccc@{}}
\toprule
Model & Time (s) & ms/probe & Memory (GiB) \\
\midrule
SmolVLM-500M & 206.11 & 182.86 & 1.01 \\
BLIP-2 & 44.81 & 39.75 & 7.22 \\
Qwen3-VL-2B & 75.55 & 67.02 & 4.06 \\
Qwen3-VL-8B & 91.47 & 81.14 & 16.44 \\
\bottomrule
\end{tabular*}
\end{table}

\subsection{Computational Cost and Reference-Set Size} \label{sec:integrated_cost}
\textbf{VLM Feature-Extraction Cost.}
Tab.~\ref{tab:vlm_inference_cost} reports the cost of evaluating all 1,127 probes for one image on an NVIDIA RTX 4090 GPU. Qwen3-VL-2B requires 75.55 seconds and 4.06 GiB of peak allocated GPU memory, compared with 91.47 seconds and 16.44 GiB for Qwen3-VL-8B. BLIP-2 and SmolVLM-500M take 44.81 and 206.11 seconds, respectively. These measurements cover semantic feature extraction and exclude association-model fitting and inference. Features can be cached for previously processed images, while each unseen image requires VLM encoding.
The reported inference times are measured with sequential probe evaluation. Since individual probes are independent, feature extraction could be further accelerated through batching or parallel execution. 
The modular encoder also allows alternative VLMs without changing the association formulation.
Overall, Qwen3-VL-2B offers a favorable balance between synthesis fidelity and computational efficiency, matching Qwen3-VL-8B in both MSE and CLIP score (Tab.~\ref{tab:ablation2}) while reducing feature extraction time by 17.4\% and peak allocated GPU memory by 75.3\%.

\begin{figure*}[t]
    \centering
    \includegraphics[width=\textwidth]{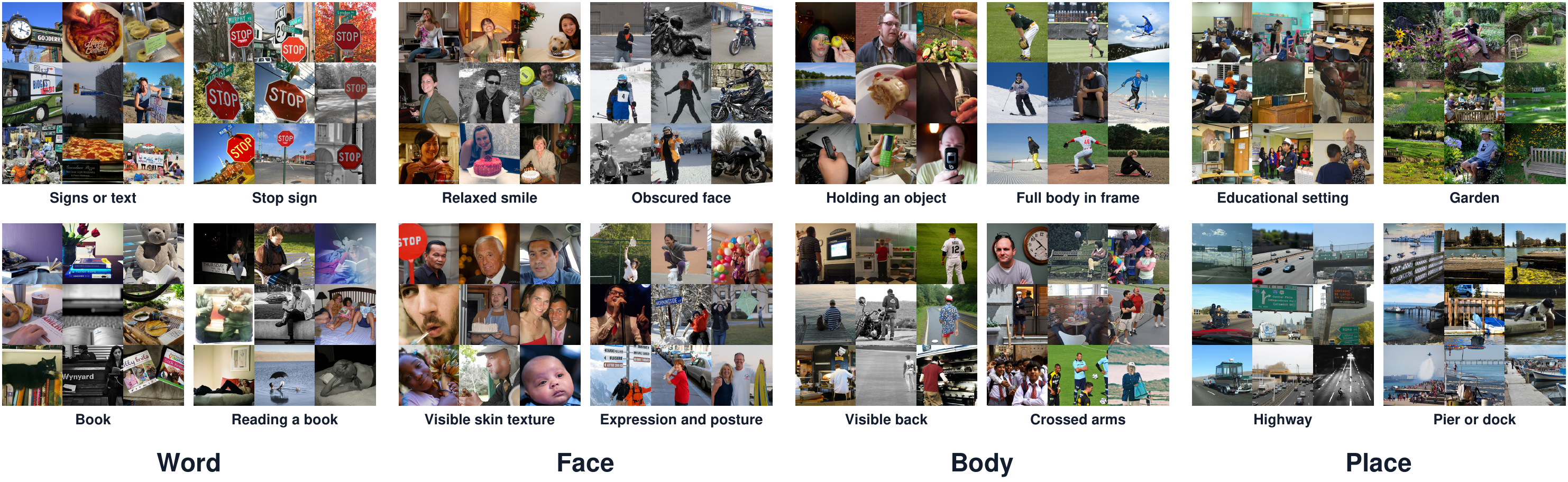}
    \caption{\textbf{Visualization of representative semantic probes
    across four semantic categories (Word, Face, Body, and
    Place).} The examples illustrate the
    semantic consistency and visual diversity of individual
    probe responses.}
    \label{fig:semantic_probes}
\end{figure*}
\begin{figure}[t]
    \centering
    \includegraphics[width=\columnwidth]{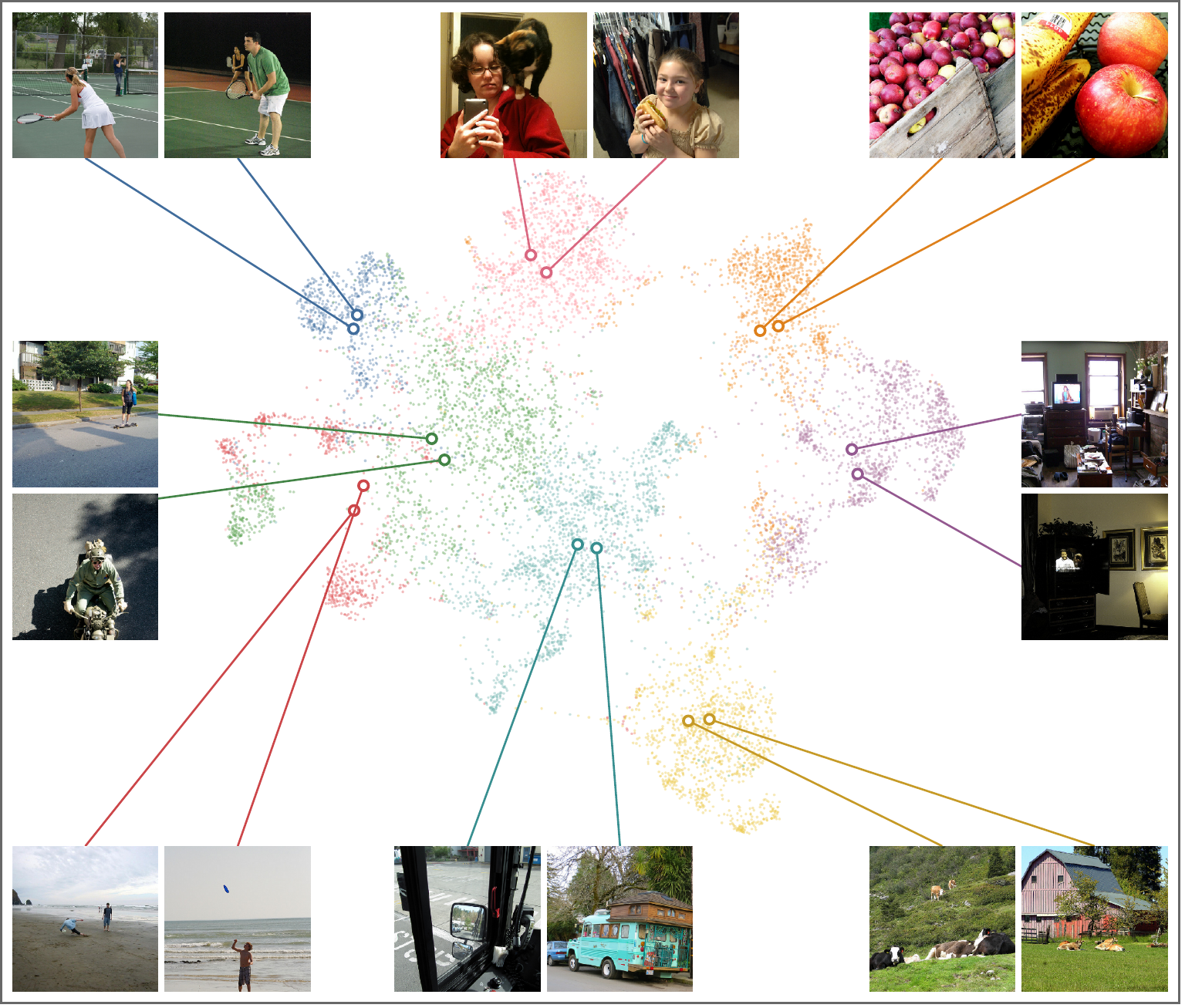}
\caption{\textbf{UMAP visualization of the brain-informed feature space.} Each point represents a stimulus, with representative images linked to their projected locations. Images with similar semantic content tend to cluster, illustrating the semantic organization of the probe-based representation.}
    \label{fig:umap}
\end{figure}

\textbf{Impact of Reference-Set Size.}
\label{sec:appendix_reference_set_size}
Of the \(N\) training images, \(R\) are used as references for associative synthesis, with \(R \leq N\). We vary \(R\) from 0.5k to 9k by randomly sampling training images. As shown in Fig.~\ref{fig:data_efficiency_comparison}(b), both low- and high-level semantic metrics exhibit diminishing gains beyond approximately 5k references, suggesting limited sensitivity to further increases in reference-set size. Each reference image is represented by 1,127 features, approximately 0.26\% of the dimensionality of SynBrain's representation (425,984 dimensions)~\citep{mai2025synbrain}. This compact representation allows us to retain all training images as references (\(R=N\)) by default, preserving the semantic diversity of the training set while keeping feature storage costs low.

\section{Interpretability Analysis}
\label{sec:experiments_interpretability}
To investigate the interpretability of NIFS, we analyze its representations from two complementary perspectives: semantic interpretability and neuroscientific interpretability. We first examine the semantic organization of the brain-informed feature space and the visual attributes captured by individual probes. We then investigate their correspondence with functional regions and the spatial organization of the human visual cortex.

\subsection{Semantic Interpretability}
\textbf{Brain-informed Feature Visualization.}
We first investigate whether the brain-informed feature space preserves semantic relationships among visual stimuli. To this end, we employ UMAP~\citep{mcinnes2018umap} to project the low-dimensional probe-based representations into two dimensions. As shown in Fig.~\ref{fig:umap}, images with similar semantic content tend to cluster together despite variations in their visual appearance. For instance, images depicting sports activities, animals, and food exhibit distinct local groupings. These observations suggest that the collective responses of semantic probes capture meaningful semantic relationships among stimuli, providing a structured representation for modeling inter-sample associations in fMRI synthesis.

\begin{figure*}[t]
    \centering
    \includegraphics[width=\textwidth]{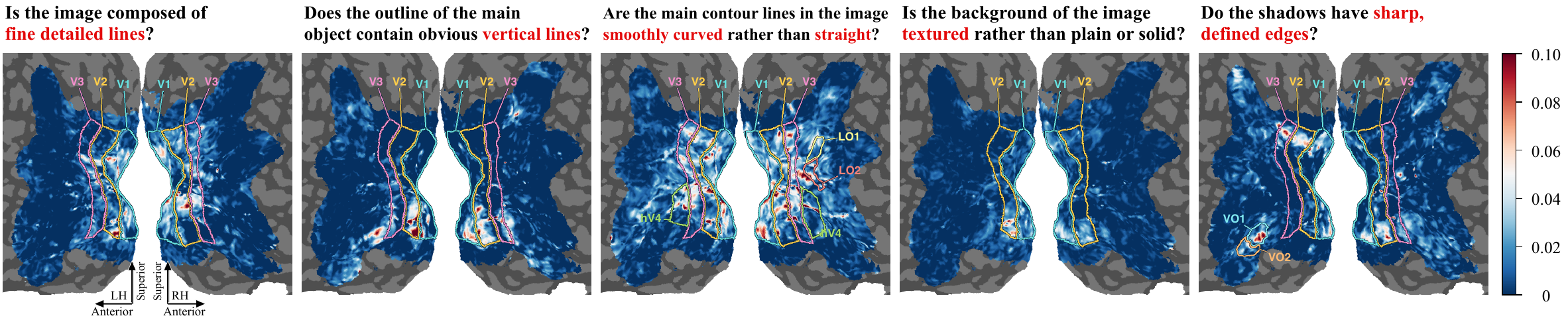}
    \caption{\textbf{Visualization of regression weights for low-level visual probes.} Voxel-wise regression weights reveal distinct spatial patterns in early visual areas for probes related to fine lines, contour orientation, curvature, texture, and shadow boundaries.}
    \label{fig:low_level_visual_attributes}
\end{figure*}

\begin{figure*}[t]
    \centering
    \includegraphics[width=\textwidth]{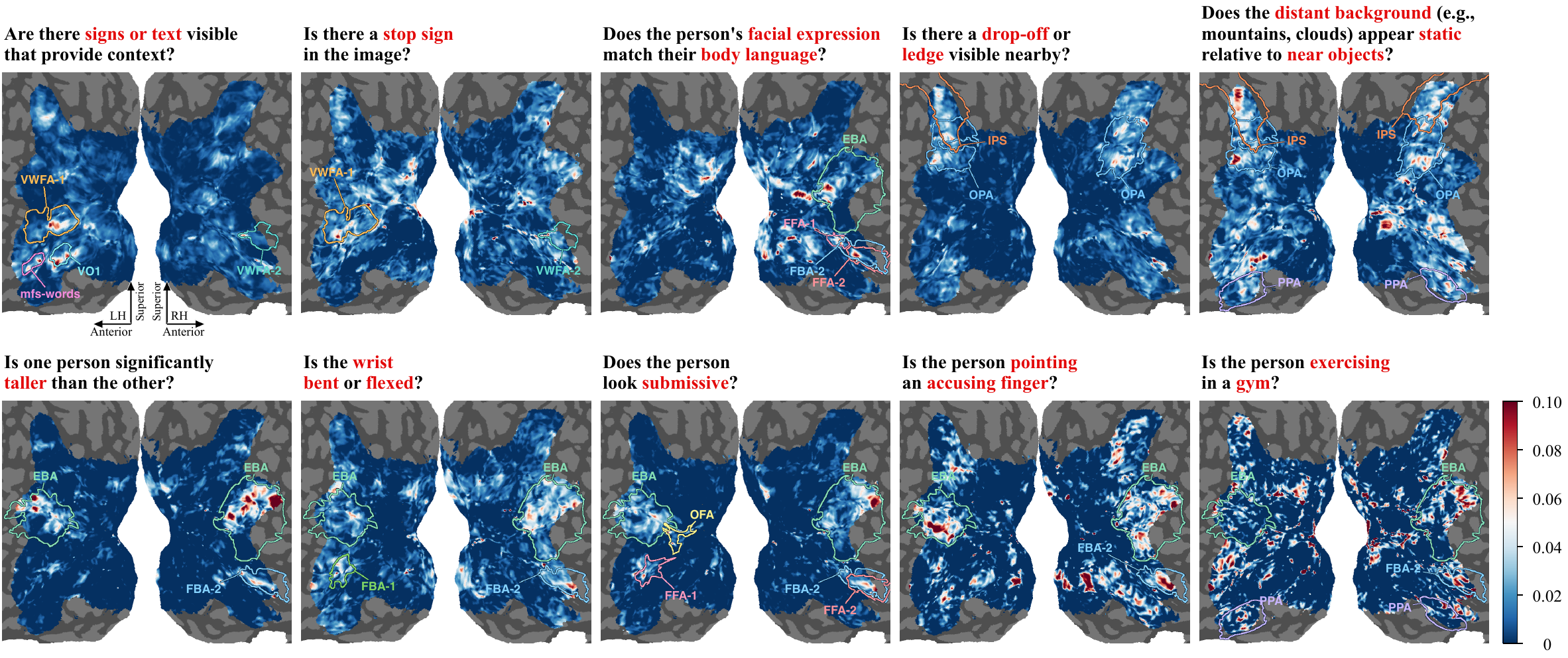}
    \caption{\textbf{Visualization of associations between high-level semantic probes and brain activity.} Probes from four semantic categories (Word, Face, Body, and Place) exhibit distinct activation patterns across functionally specialized visual regions.}
    \label{fig:category_selective_probes}
\end{figure*}

\textbf{Semantic Probe Visualization.}
Beyond the overall semantic structure of the brain-informed feature space, we further investigate the interpretability of individual semantic probes. As shown in Fig.~\ref{fig:semantic_probes}, we visualize 16 representative probes across four semantic categories: Word, Face, Body, and Place. For each probe, we present the top nine images ranked by activation score in the NSD training set. These examples exhibit semantic consistency despite variations in appearance, viewpoint, and background. For instance, the book-related probes distinguish the presence of books from reading activities, while body-related probes describe specific postures and human-object interactions. These observations illustrate how individual dimensions of the brain-informed feature space represent explicit and fine-grained visual attributes.

\subsection{Neuroscientific Interpretability}
To assess the biological plausibility of NIFS, we investigate the correspondence between visual probes and cortical representations. Specifically, we map the brain-informed features to fMRI signals and visualize the learned voxel-wise regression weights of individual probes on cortical flat maps. 

\begin{figure*}[t]
    \centering
    \includegraphics[width=\textwidth]{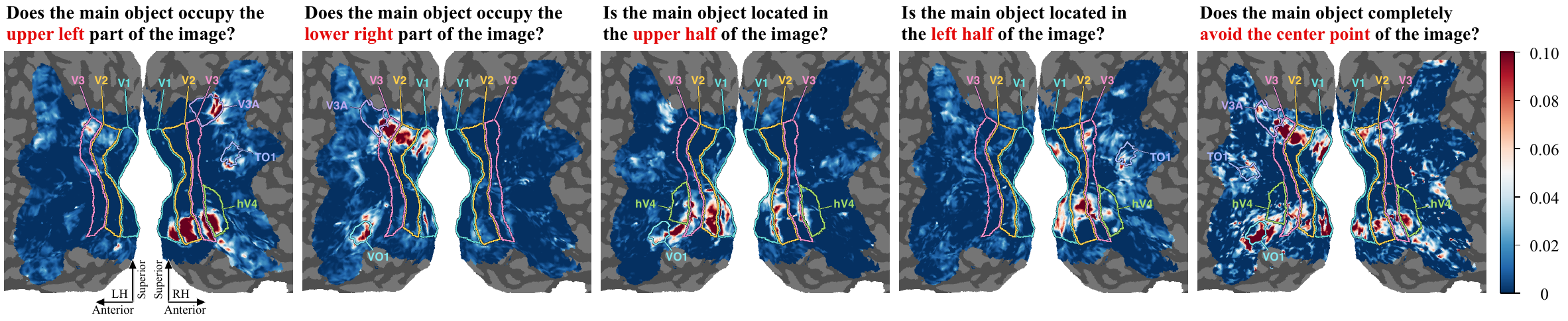}
    \caption{\textbf{Retinotopic mapping of spatial location probes.} The first four cortical maps reveal the contralateral and inverted organization of the visual field, while the last highlights eccentricity-dependent cortical representations.}
    \label{fig:retinotopic_mapping}
\end{figure*}

\textbf{Vision-Brain Correspondence.}
\label{sup:section_visual_head}
We first examine the cortical distributions of probes describing low-level visual attributes. As shown in Fig.~\ref{fig:low_level_visual_attributes}, probes targeting fine lines, vertical contours, and background textures exhibit high positive weights in early visual areas (V1--V3). The probe describing smoothly curved contours additionally exhibits localized high weights in hV4, LO1, and LO2, while the probe targeting sharp shadow edges shows additional peaks in VO1 and VO2. These observations are consistent with the functional organization of the visual cortex in processing visual features such as orientation, texture, and shape~\citep{wandell2007visual,grill2004human}.

We further investigate the correspondence between higher-level semantic probes and category-selective visual regions. As shown in Fig.~\ref{fig:category_selective_probes}, probes related to textual information (``signs or text'' and ``stop sign'') exhibit elevated weights in word-selective regions, including VWFA-1, VWFA-2, and mfs-words. Scene-related probes describing spatial boundaries and distant backgrounds show correspondence with scene-selective regions (OPA and PPA) and spatial processing regions (IPS). Probes targeting body configurations and gestures (``wrist bent'', ``taller'', and ``pointing an accusing finger'') exhibit prominent weights in EBA and FBA, consistent with the functional organization of body perception~\citep{kanwisher2010functional}. Interestingly, probes involving multiple semantic attributes exhibit distributed cortical weight patterns. For instance, the probes describing facial expressions and submissive behavior exhibit elevated weights in both face-selective (FFA) and body-selective (EBA and FBA) regions. Similarly, the probe describing a person exercising in a gym exhibits localized high weights in both body-related (EBA and FBA) and scene-related (PPA) regions. These observations suggest that the visual probes capture fine-grained semantic attributes and their distributed associations with functionally specialized visual regions.

\textbf{Retinotopic Mapping.}
Beyond attribute-specific cortical correspondence, we further investigate whether NIFS captures the retinotopic organization of the human visual cortex~\citep{wandell2007visual,sereno1991borders}. As shown in Fig.~\ref{fig:retinotopic_mapping}, spatial location probes exhibit cortical weight distributions consistent with the contralateral and inverted organization of the visual field. Specifically, the probe targeting the ``upper left'' region exhibits high regression weights in the ventral portions of the right early visual cortex (V1--V3), whereas the ``lower right'' probe predominantly highlights the dorsal portions of the left early visual cortex. Additional localized high weights are observed in V3A, hV4, and VO1. Similarly, the ``upper half'' probe exhibits elevated weights in bilateral ventral visual areas, while the ``left half'' probe predominantly emphasizes the right visual cortex, extending beyond V1--V3 to hV4 and TO1.

Furthermore, the probe describing whether the main object avoids the image center exhibits a distinct spatial distribution consistent with eccentricity-dependent cortical organization~\citep{dumoulin2008population}. Across bilateral V1--V3, voxels representing greater visual eccentricities consistently exhibit higher mean regression weights than those representing the central visual field. These spatial correspondences emerge from the learned mapping between probe representations and fMRI signals without explicitly imposing retinotopic constraints, further supporting the biological plausibility of NIFS.

\section{Conclusion}

In this paper, we propose NIFS, an interpretable fMRI synthesis framework guided by neurocognitive priors. By embedding visual stimuli in a low-dimensional, brain-informed feature space and leveraging similarities to reference images, NIFS addresses the limitations of black-box and data-intensive approaches. It provides an interpretable representation that enables transparent vision–brain correspondence.
The framework captures physiological principles, including retinotopic organization, while reducing data requirements. Extensive experiments demonstrate SOTA performance at voxel and semantic levels, with strong robustness in few-shot settings.
Moving forward, while current probes effectively capture primary features, expanding probe diversity in future work will further unlock fine-grained structural interpretability and enhance low-level semantics.

\backmatter

\bmhead{Acknowledgements}
We thank the Natural Scenes Dataset (NSD) team for making the data publicly available. Collection of the NSD was supported by the U.S. National Science Foundation under Grants IIS-1822683 and IIS-1822929.

\section*{Declarations}
\bmhead{Funding}
This work was supported by National Natural Science Foundation of China (grant Nos. 62376068, U24A20340, and 62350710797).

\bmhead{Competing interests}
The authors have no relevant financial or non-financial interests to disclose.

\bmhead{Ethics approval and consent to participate}
This study conducted a secondary analysis of publicly available human fMRI data from the Natural Scenes Dataset (NSD). The original experimental protocol was approved by the University of Minnesota Institutional Review Board, and written informed consent was obtained from all participants. No new participants were recruited, and no new human-subject data were collected for the present study.

\bmhead{Consent for publication}
Not applicable.

\bmhead{Data availability}
The Natural Scenes Dataset (NSD) used in this study is available at \url{https://naturalscenesdataset.org/}.

\bmhead{Materials availability}
No additional materials were used beyond those described in the manuscript and referenced repositories.

\bmhead{Code availability}
The code implementing NIFS will be made publicly available upon publication.

\bmhead{Author contributions}
Guoying Sun contributed to the study conception, methodology design, algorithm implementation, experiments, and manuscript preparation. Weiyu Guo supervised the research and contributed to the study conception, methodology development, and manuscript refinement. Tong Shao contributed to figure preparation, experimental analysis, and manuscript revision. Haijin Zeng, Jie Liu, Yandong Guo, and Jingyong Su contributed to research supervision, manuscript review, and editing. All authors approved the final manuscript.

\bibliography{sn-bibliography}%
\end{CJK*}
\end{document}